# Neuron-like Material Chaos Enables Energy-Efficient Machine Learning

Vivek Dey, Jaise Johnson, Guna Sai Chintada, Pramod Yadav, Uddipan Ghosh, Shubham Kumar Parate, Anchal Chaudhary, Utkarsh Khandelwal, Anshu Pandey, Ankit Rao, Vini Gautam, Ritesh Agarwal, Nithin Nagaraj*, and Pavan Nukala*

V. Dey, J. Johnson, G. S. Chintada, P. Yadav, S. K. Parate, A. Rao, V. Gautam, P. Nukala
Centre for Nanoscience and Engineering, Indian Institute of Science, 560012, India
E-mail: pnukala@iisc.ac.in

U. Ghosh, A. Pandey
Solid State and Structural Chemistry Unit, Indian Institute of Science, 560012, India

N. Nagaraj
Complex Systems Program, National Institute of Advanced Studies, IISc. Campus, 560012, India
E-mail: nithin@nias.res.in

A. Chaudhary
Electronics and Communication Engineering, Indian Institute of Information Technology, 600127, India

U. Khandelwal, R. Agarwal
Department of Materials Science and Engineering, University of Pennsylvania, Philadelphia, Pennsylvania 19104, USA

## Abstract

Chaos is ubiquitous in biological systems, from the bursting dynamics of individual neurons to the collective activity of neural networks. Yet its potential remains largely unexplored in brain-inspired computing, raising the question of whether a more energy-efficient paradigm has been overlooked. Here, we introduce chaos-based in-materio learning, in which chaos in physical material systems serves as the computational platform. We establish signals from primary hippocampal neurons, and avalanches in material platforms, including percolative 2D memristive networks, nanoparticle assemblies, and Barkhausen's noise in ferroelectrics, are manifestations of chaotic dynamics with positive Lyapunov exponents. Leveraging them as sources, we realize the first hardware implementation of Neurochaos Learning and demonstrate classification tasks from small datasets to benchmarks such as MNIST, with F1 scores between 0.75-0.9 for mildly chaotic sources ($0 < \lambda < 1$). Despite its simplicity, our architecture surpasses deep learning (DL) in continual-learning tasks and remains robust against noise. Crucially, mitigation of catastrophic forgetting, a fundamental problem with DL, enables an energy advantage by one to two orders of magnitude in continual learning compared to RRAM based crossbar architectures. Our work positions in-materio chaos based hardware on the roadmap of neuromorphic computing and reveals a direction for energy efficient AI.

## 1. Introduction

Biological neurons and neural networks are largely characterized by chaotic dynamics spanning multiple spatial and temporal scales.[1] In most brain-inspired computing architectures, however, computation is primarily based on periodic, synchronized, or rate-encoded neuronal activity, while the underlying chaotic dynamics are largely treated as noise rather than as a computational resource.[2–4] Moreover, significant body of work on neuromorphic hardware seeks to physically implement established neural-network architectures, whereas the possibility of constructing hardware around chaos itself remains largely unexplored. There is, however, a growing line of thought that the extraordinary energy efficiency of the brain may, in part, arise from its ability to utilize chaos for computational tasks.[5]

Attempts to harness chaotic signals for computation have thus far largely been limited to the implementation of the Neurochaos Learning (NcL) algorithm at a software level for solving a wide range of classification[6,7] and regression tasks,[8] with good performance metrics.[9] NcL fundamentally relies on the principle of “transitivity”, i.e. given enough time, a chaotic trajectory ($\lambda > 0$) spans every point in the phase map. This trajectory can thus be used to compare against input signals, with transitivity guaranteeing a definite comparison, allowing for encoding the input data into features associated with the chaotic trajectory (time, average, energy, entropy). Such a feature transformation is adept at classification tasks.[6,7]

The NcL architecture (Figure 1a) consists of a layer of independent chaotic neurons, represented by piecewise-linear one-dimensional chaotic maps, typically the Generalized Lüroth Series (GLS) maps (shown in Figure S1 and described in Supplementary Text 1) in software. Each raw feature of a training instance acts as a stimulus for these chaotic neurons, which continue firing until the trajectory approaches within a value $\epsilon$ of the input ($V_0$), at which point the neuron stops firing, and the input feature transformed. Training involves identifying an optimal $\epsilon$ that maximizes classification performance on validation datasets, or equivalently, identifying stochastic resonance (SR). During inference, feature transformation is performed from the resulting neural traces of a test dataset at SR, followed by classification using either a simple cosine-similarity distance measure or standard machine-learning classifiers (Hybrid NcL-ML).[10] Further details on training and inference using GLS neurons and the NcL architecture are provided in ref. [11] and summarized in the SI (Supplementary Text 1 and Figure S1).

A critical missing step is the physical realization of such biologically inspired chaos-based learning architecture. This is fundamentally different from implementing conventional neural networks in emerging devices, or from reservoir[3] and probabilistic computing[4] approaches realized from material dynamics. Realizing this paradigm in hardware therefore requires identifying material systems that intrinsically generate neuron-like chaotic signals owing to atomistic dynamical processes, and some quantitative measures correlating the degree of chaos and performance.

There has been a growing body of literature exploring percolative networks and memristive systems exhibiting crackling electrical noise similar to that in biological neural networks, characterized by avalanches and their power-law dynamics. In particular, such noise was studied experimentally and modelled in percolative nanoparticle and nanowire networks (Sn nanoparticle, Ag nanowire)[12,13] and in Metal Insulator Metal (MIM) structured memristors such as Ag-hBN-Cu,[14,15] Ag-YSZ-TiN,[14] and granular memristors (Au-Au/AgBr-Au).[16]

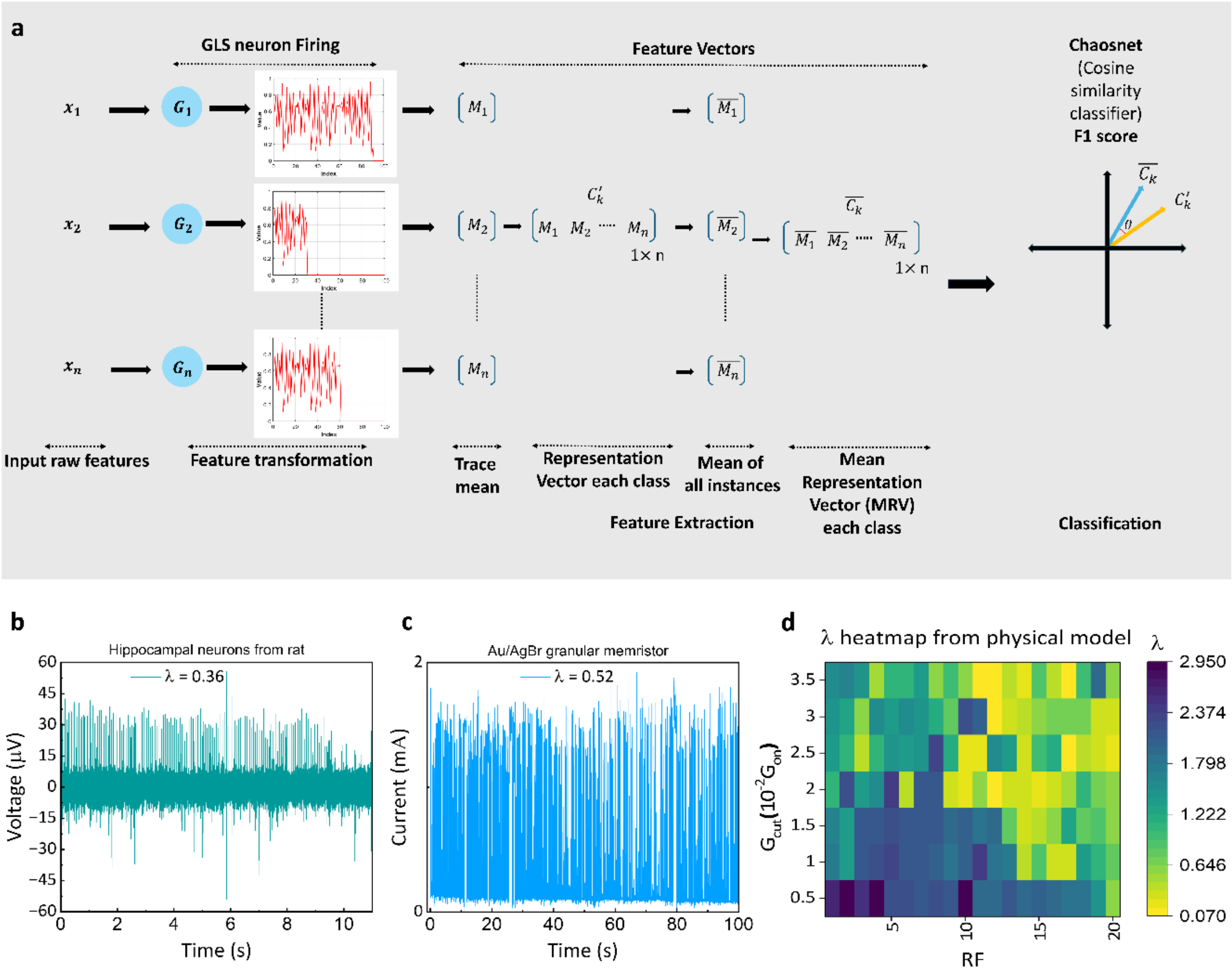

**Figure 1.** Neurochaos Learning algorithm and chaotic device characterization. a) Conventional NcL architecture based on a generalized mathematical GLS neuron. b) Spontaneous extracellular electrical activity recorded from cultured rat hippocampal neurons. The neuronal signal exhibits irregular temporal fluctuations and intermittent spiking activity, with an estimated largest Lyapunov exponent of $\lambda \approx 0.36$. c) Experimental current trajectory measured at a constant voltage bias from an Au-Au/AgBr-Au granular memristor with $\lambda \approx 0.52$. d) Phase map of Lyapunov exponents extracted from simulated current time series for different network parameter combinations in the physical model of Ag-hBN-Cu memristive system, described in Supplementary Text 3 and Fig. S6. The estimated Lyapunov exponent for 21 different memristive device trajectories is listed in Supplementary Table S1.

In all these systems, the migration of Ag particles or atomic clusters involving filament formation and rupture results in correlated electrical dynamics.[15] In addition to these systems, Barkausen’s noise observed in ferroelectric systems also exhibits similar kind of electrical crackling behavior.[17] Noise from such devices has been explored to realize basic computational schemes such as reservoir computing[3,18,19] and probabilistic computing.[4,20,21]

Here, we present chaos-based in-materio computing, a framework that exploits deterministic chaos emerging intrinsically in physical material systems. We show that electrical time series characterized by avalanches across multiple experimental material platforms mentioned above are in fact deterministic chaotic signals similar to those in real biological neuronal systems. Using these chaotic signals,[14,15] we first validate the approach in software using NcL framework on benchmark diverse small-scale datasets and large, complex MNIST dataset. We show that mildly chaotic sources ($0 < \lambda < 1$) show a strong classification performance. Compared to conventional deep learning approaches, we show that NcL with physical chaotic sources exhibits improved noise robustness and reduced training complexity.

Finally, we realize a first analog hardware implementation of NcL and demonstrate competitive performance on our benchmark multi-class classification tasks (both small and MNIST datasets). Our simple hardware already not only outperforms deep learning models (CNN) in continual learning, where previously acquired knowledge is retained while adapting to new tasks without catastrophic forgetting, but also shows one to two orders of magnitude energy advantage compared to RRAM based crossbar architectures in tasks of continual learning. These observations make a strong and competitive case for chaos-based in-materio computing approaches, establishing deterministic chaos (as against general non-linearity) as a powerful computational resource.

# 2. Results and Discussion

## 2.1. Sources of Neurochaos

### *2.1.1. Chaotic Dynamics of a Biological Neuron*

First, we study the dynamics of spontaneous electrical activity from real biological neuronal signals. Primary rat hippocampal neurons were cultured on a custom-fabricated $8 \times 8$ microelectrode array (MEA) chip using a protocol adapted from Beaudoin *et al.*[22] (details in the Experimental Section). The recorded neuronal signals exhibit irregular temporal fluctuations, exhibiting crackling-behavior, as discussed in detail in Supplementary Text 2 and Fig. S4.

To understand whether the same signals can be seen from the lens of deterministic chaos, we estimated the largest Lyapunov exponent ($\lambda$), using a procedure described in Supplementary Text 4. Lyapunov exponent ($\lambda$) quantifies the average exponential divergence or convergence of nearby trajectories in a phase space. Specifically, if $\lambda > 0$, the system exhibits chaos due to a sensitive dependence on initial conditions;[23,24] if $\lambda < 0$, the trajectory converges to a stable fixed point or limit cycle (non-chaotic behavior); and if $\lambda = 0$, the trajectory corresponds to a neutral or periodic orbit in the embedded space and dimension. These neuronal signals exhibit a positive ($\lambda$) of ~ 0.36 supporting the presence of chaotic dynamics required for NcL.

### ***2.1.2. Chaotic Dynamics of Material Systems***

The following materials systems were considered to evaluate if the “electrical noise” due to atomistic dynamics can be reinterpreted as deterministic chaos in an underlying dimension. The corresponding device architectures are described in the methods section (also shown in Figure S3). It may be noted that, all of these systems were studied in earlier works for their crackling noise behavior.[14,16,25]

a) Ag-hBN-Cu can exist in two different memory states as discussed in ref. [14]: High Resistance State (HRS) and Low Resistance State (LRS). HRS is characterized by presence of Ag clusters intercalated in between vdW hBN layers. These clusters dynamically reorganize governed by redox reactions, electric field and Joule heating. Such a dynamic percolative tunneling network of Ag clusters results in electrical noise as shown in Figure S2. However, the LRS is characterized by electrical noise that arises from the formation and rupture of multiple filaments that shunt the electrodes. The formation of multiple filaments and their dynamics resulting in current spikes is unique to systems with point defect such as CVD grown hBN replete with N vacancies (Figure S2). Given the different physics of noise generation, the HRS and LRS can be considered as two independent systems, described more in detail in ref. [14].

b) Yttria-doped Zirconia is another system that is replete with point defects: oxygen vacancies, and Ag-YSZ based memristors also show electrical noise (Figure S2) with similar statistical characteristics (avalanches, power laws and their exponents) as the LRS of Ag-hBN.

c) Next, we also considered Au/AgBr nanoparticle based granular memristors, studied in ref. [16]. In such devices, metallic granules embedded in an insulating matrix form a network of nanoscale tunneling junctions that govern charge transport. The resistance switching and fluctuations arise from the field-driven hopping of charge carriers between granules and the reconfiguration of local conduction paths.

d) Finally, Barkhausen’s noise from a 2D ferroelectric $In_2Se_3$ is also evaluated as possible source of chaotic time signals. The application of the electric field in the plane in $In_2Se_3$ results in the creation of sliding faults, the interaction of which results in mechanical shocks. Piezoelectric coupling renders these shocks in electrical domain as electrical “noise”. Such electromechanical shocks act as precursors for crystal-amorphous phase transition in 2D ferroelectrics.[25]

All these devices (architectures are shown in Figure S3) were characterized by first applying a constant bias ($V_{bias}$, and simultaneously measuring the output current with respect to time to obtain different long duration time series data, at a sampling interval of 10 ms, and total sampling time of 1000 secs (except in granular memristors, where the interval is 100 µs due to fast switching dynamics[16]). Some of these recordings from the representative devices are shown in Figure 1c (see Figure S2 for all the experimental trajectories). Overall, we evaluated 21 experimentally obtained time series from all these materials systems as sources of neurochaos.

In addition to these experimental time series, we use synthetic trajectories generated from a physical network model of a 2D MIM memristor, which models the atomic filament switching dynamics in Ag-hBN-Cu memristor in the High Resistance State (HRS) (see Video S1). The details of the model are presented in ref. [15] (also summarized in Supplementary Text 3). The system is simulated as a network of intercalated Ag atoms (nodes) embedded within the van der Waals gaps of hBN layers where upon application of bias, atomic-scale filaments between the nodes form (through electromigration) and rupture (through Joule heating and filament instability), leading to spiky time-series signals (events and avalanches) of the overall tunnelling current of the network, as illustrated in Figure S5 and explained in Supplementary

Text 3 (also see Video S1 for the dynamics). The network is parametrized by two network connectivity parameters (see Supplementary Text 3): $G_{cut}$ and RF. $G_{cut}$ is the maximal conductance in an edge, above which an atomic filament dissolves due excessive heating, and RF (reduction factor) characterizes the multistep dissolution process of the filament. Out of 140 combinations of ($G_{cut}$, RF) values represented as a parameter map in Figure S6, only a subset of the map (shown as violet color in Figure S6a) represents correlated avalanches and crackling behavior. However, in this work we evaluated the time series signals generated from all 140 points in the parameter space as potential neurochaotic sources, by estimating their Lyapunov exponents.

We estimated the Lyapunov exponent ($\lambda$) of the 21 experimentally obtained and 140 synthesized time series, using a standard procedure described in refs. [26,27], and summarized in Supplementary information (Supplementary Text 4 and Figure S7).

Supplementary Table S1 lists the largest Lyapunov exponent values for all 21 experimental trajectories used for NcL. Figure 1d presents the parameter map derived from the physical model, with the color scale representing the value of $\lambda$ on each of the 140 pixels. We observe that all the 161 time series trajectories (21 experimental + 140 model based) can be interpreted as deterministic chaotic signals, with $\lambda$ values ranging from 0.07 to 2.95 (based on attractors reconstructed with the optimal embedding dimension). From the synthetic signals, while all the 140 time series signals are chaotic, only a part of the parameter map corresponds to crackling noise.[15]

## 2.2. MNIST Image Classification Using NcL

Using these physical chaotic sources in a modified NcL architecture, next we demonstrate classification on the MNIST digit dataset at an algorithmic level and identify the characteristics of optimal sources that enhance the classification performance. The MNIST dataset[28] is a widely used publicly available benchmark for classification tasks in machine learning that contains 70,000 grayscale images of handwritten digits (0–9). Each image has a resolution of 28 × 28 pixels, with 60,000 samples in the training set and 10,000 in the test set. The dataset encompasses a wide variety of writing styles and digit shapes, making it a standard testbed for evaluating classification algorithms. Figure 2a illustrates the architectural layout of NcL, which consists of three fundamental processing stages: source excitation, feature extraction, and classification.

**Source excitation**: Source (memristive/ferroelectric) is excited in a 2-terminal configuration by a constant voltage ($V_{bias}$). The chaotic trajectory of current signal is recorded, with its instantaneous value continuously compared with the input stimulus. To this end, we first normalize the input image pixels and flatten the pixels to a $1 \times 784$ vector, each of which is compared against the normalized neurochaos source trajectory. The output neural trace is the neuron firing trajectory from $t = 0$ to $t = T$, where at $t = T$, the trajectory enters an $\epsilon$ (noise intensity) neighborhood of the corresponding input stimulus value. The input then is feature transformed into either mean or time of the trajectory or a combination of these. $\epsilon$ is a hyperparameter that needs to be tuned to optimal performance. Intuitively, we note that for $\epsilon = 0$, comparison between the stimulus and the trajectory becomes challenging, often demanding longer trajectories, whereas for large $\epsilon$, the $T$ is very small, which does not provide sufficient length of the trace to extract meaningful features. It may be noted that determining the optimal $\epsilon$ constitutes the training part of the algorithm (discussed in detail later).

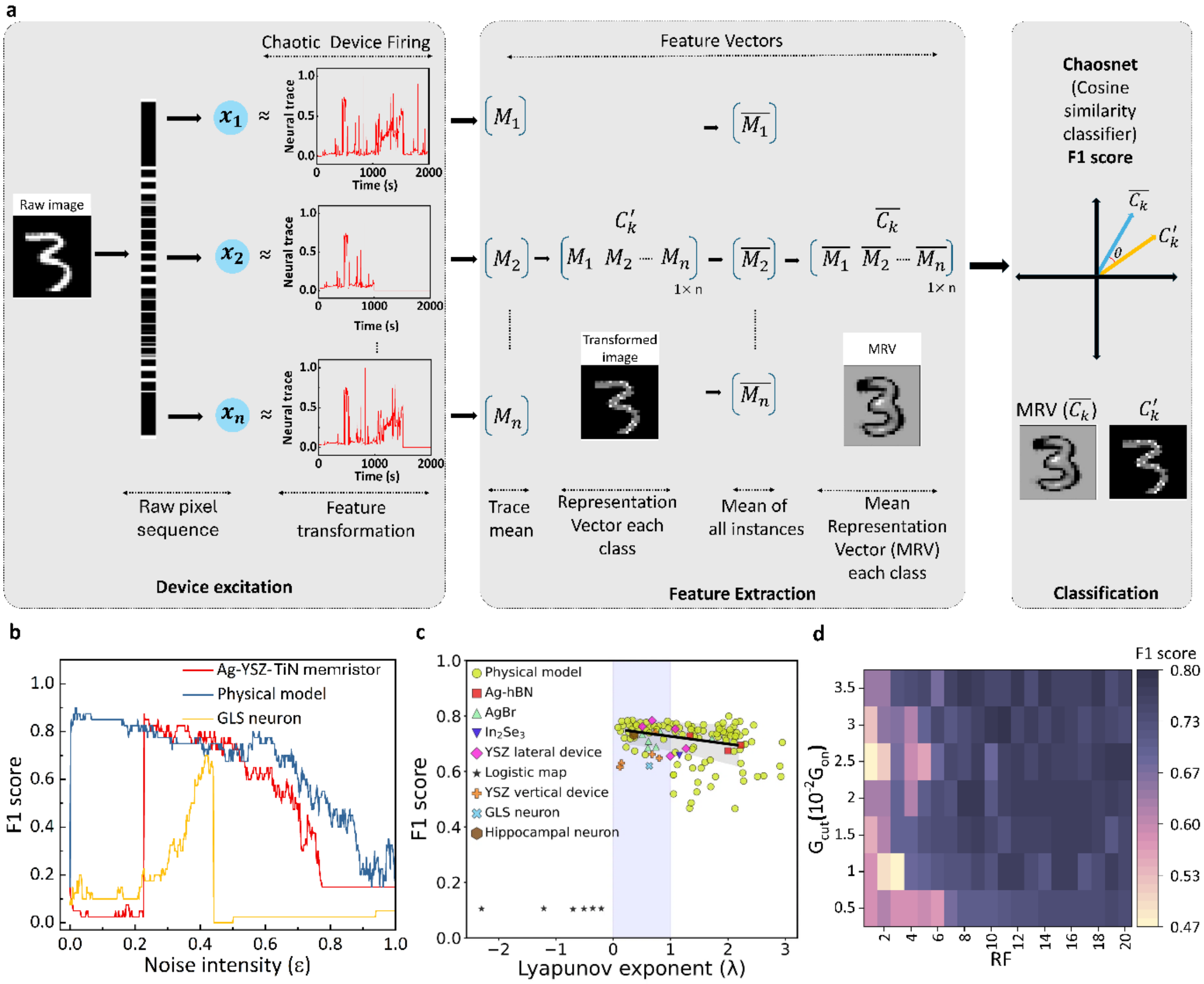

**Figure 2.** Neurochaos Learning architecture and MNIST classification. a) Schematic of the Neurochaos Learning framework. An MNIST digit image is flattened into a 784-dimensional vector, and each pixel is encoded into a chaotic trajectory to generate a mean response feature vector. Class templates are stored in memory, and classification is performed using cosine similarity. b) Validation F1 score obtained with different noise levels ($\varepsilon$) introduced to the stimulus showing the stochastic resonance behavior. Optimal $\varepsilon$ at which F1 score is maximum defines the condition of stochastic resonance, and finding it constitutes training in NcL. c) F1 vs Lyapunov exponent ($\lambda$) for different experimentally observed and physically modelled chaotic memristive systems, the mathematical GLS neuron, the logistic map, and the hippocampal neuron. d) F1-score map obtained for different network parameter combinations in the physical model of Ag-hBN-Cu memristive system, described in Supplementary Text 3.

**Feature extraction**: For each pixel, we extract features such as mean value ($M_n$) and firing time from the neural trace and use one or more of these statistical measures as a compact feature (s) representing the nonlinear transformation of the source dynamics with respect to the input. During training, average $M_n$ over several training images/datasets in a particular class (instance per class) is estimated as $\bar{M}_n$ (Figure 2a). The collection of all the $\bar{M}_n$'s from n = 1 to 784 constitutes a $1 \times 784$ mean representation vector ($\bar{C}_k$, Figure 2a), where k represents a particular class (k = 1, 2, 3, ..., 10 for MNIST dataset). The transformed image and its $\overline{C_3}$ representation is shown in Figure 2a.

**Classification**: The classification procedure involves two stages: training and testing. During training, $\bar{C}_k$ is computed from 21 images of each class from the training/validation dataset, for 100 different values of $\epsilon$ (hyperparameter) in the range [0, 1] with a step size of 0.01. Macro F1 scores are evaluated across all the classes and hyperparameter values in the validation dataset. Identifying the optimal $\epsilon$ corresponding to the maximum F1 score, constitutes the end of training. Optimal $\epsilon$ (noise) enhances the discrimination of non-linear features, and this corresponds to the idea of stochastic resonance.[29–31] Figure 2b shows the dependence of F1 score on $\epsilon$, with the SR point indicated for three representative chaotic sources (experimental data from a device, simulation based trajectory and a mathematical GLS neuron). Figure S8 illustrates F1 score as a function of $\epsilon$ across many more experimental and simulated trajectories. Note that, on the software, training on a set of 21 images per class (out of the 60000 training images of MNIST dataset) is good enough in the context of NcL to obtain an F1 score of 0.8 (at optimal $\epsilon$), and any further increase in the training data set does not yield significant improvements in our simple classification scheme (see Figure S9), a manifestation of the fact that NcL gives very good classification performance at low number of training samples.

In the testing stage, each test image is passed through the trained NcL network (operating at SR) and $C^{test}$ is computed. The cosine similarity between $C^{test}$ and the $\bar{C}_1, \bar{C}_2, \ldots, \bar{C}_{10}$ is computed, and the label corresponding to the smallest distance from cosine similarity is assigned as the predicted class. The overall performance is then quantified using the macro test F1 score, evaluated on a batch of 1000 images from the MNIST test dataset. We compiled the macro test F1 scores for all our chaotic sources and plotted them as a function of $\lambda$ (Figure 2c). We observe that for mildly chaotic sources ($0 < \lambda < 1$), the classification performance with maximum test F1 score is $\sim 0.81$. At $\lambda > 1$, the test F1 score show a wider spread 0.4-0.8, implying inconsistent performance and a lower average classification performance. For non-chaotic trajectories ($\lambda < 0$, generated from discrete 1D logistic maps[32]), the F1 scores drastically drop to $\sim 0.1$ indicating very poor performance, a sanity check of the fact that NcL requires chaotic sources. Thus, the best classification performance for the MNIST dataset is achieved for mildly chaotic sources ($0 < \lambda < 1$). Particularly, we note that the real biological neuronal signals that we analysed are also mildly chaotic with $\lambda \sim 0.36$, showing a good classification efficiency (F1 score of 0.75). Interestingly, even in the context of ANNs, it is believed that mildly chaotic neurons are beneficial for learning.[33]

## 2.3. Hardware Implementation of NcL

Next, we demonstrate a physical implementation of Neurochaos Learning (NcL), by designing and building a single channel analog hardware system that uses chaotic memristive dynamics for feature transformation (Figure 3a).

We first evaluate the hardware performance with complex multi-class MNIST handwritten digit dataset (0-9). For this, we first down sample each $28 \times 28$ image to $14 \times 14$ pixels and then flatten it into a 196-dimensional input pixel vector and scale the pixel intensities to match the effective TIA output range, using the maximum unsaturated TIA voltage (4.92 V) as the reference. We then apply sparser encoding by removing zero-valued pixels, reducing the sequence length (for example, to 67 elements for the representative sample shown in Figure 4a). This compression enables higher-throughput hardware processing. This pixel sequence is then fed to the NcL hardware, where the memristor current signal $I(t)$ is converted into a voltage signal $V(t)$ using a transimpedance amplifier (TIA) as shown in Figure 3a. The comparators compare $V(t)$ with the pre-scaled input pixel value $x_i$. When $V(t)$ enters the tolerance window defined by, $x_i - \epsilon < V(t) < x_i + \epsilon$, the comparator outputs differ, producing a high output from the XOR gate and terminating the comparison. Simultaneously, a parallel RC circuit (Figure 3a) integrates the memristive signal $V(t)$, and the final capacitor voltage at termination represents the mean value of the trajectory, which we use as a transformed feature. We also record the time required for $V(t)$ to reach the threshold window during Python controlled data acquisition. Together, these two quantities, [*mean, time*], form the transformed hardware feature vector. At downstream, we reconstruct the original 196-dimensional representation by reinserting zeros at the stored pixel locations and use the resulting feature vector for classification (Figure 4a). We automate the entire training and testing workflow, which interfaces the analog hardware with the source meter (Figure 3b). Motivated by our software NcL results showing improved performance in low-data regimes (Figure S10), we use only 20 training samples per class. We perform feature transformation for both training and testing directly on board at the optimal stochastic resonance operating point ($\epsilon = 0.05$) and use the resulting train and test feature vectors for cosine similarity-based classification and F1 score evaluation. Using this approach, we achieve a macro test F1 score of 0.89, interesting more than what we could achieve while classifying on software, with the confusion matrix presented in Figure 4c summarizing performance across 500 test samples (50 per class).

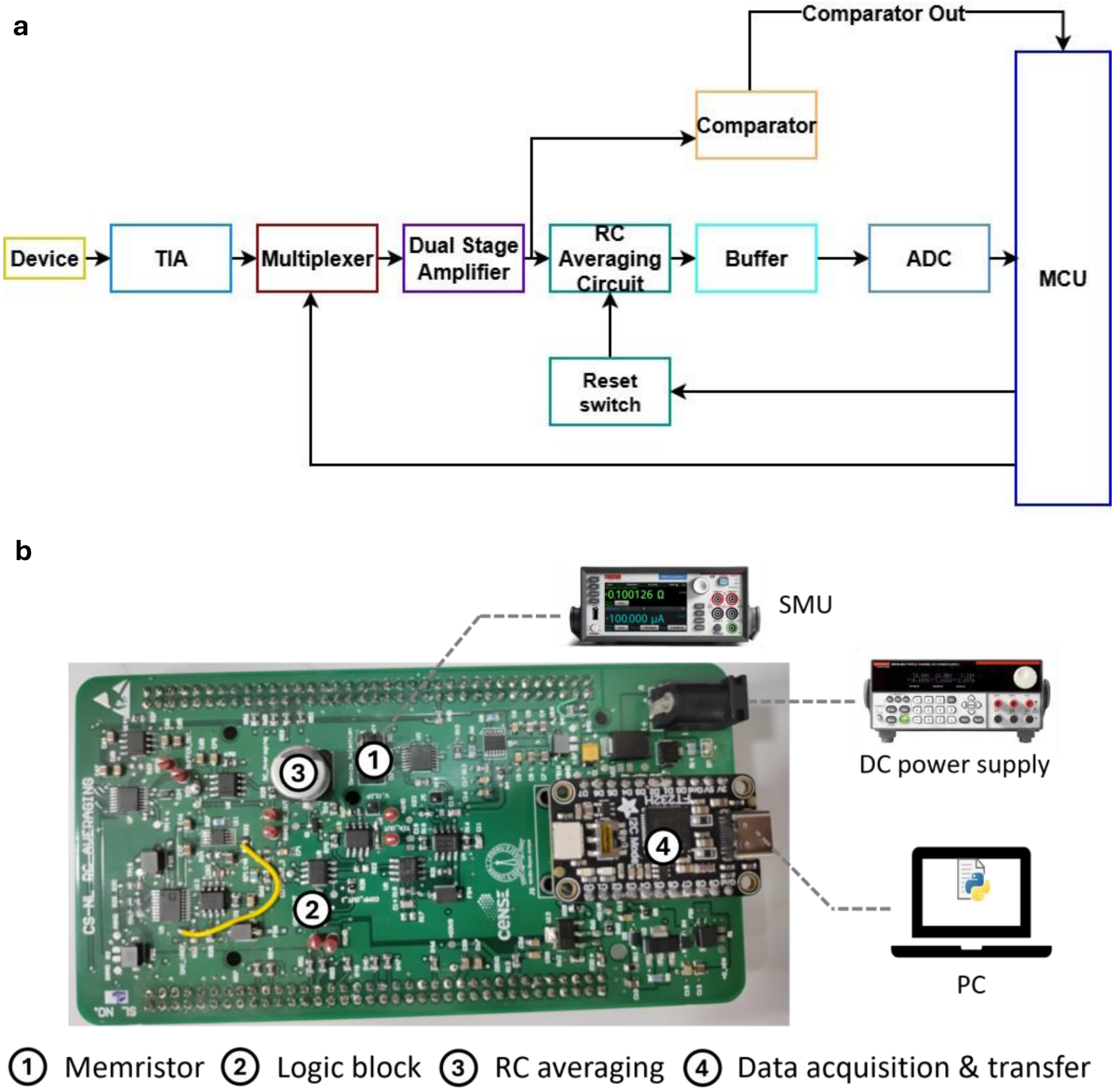

**Figure 3.** Neurochaos Learning hardware setup. a) Schematic of the Neurochaos Learning hardware architecture, illustrating the circuit modules used for signal generation and nonlinear transformation of input features. b) Photograph of the implemented NcL hardware platform integrating the memristor and supporting electronic modules.

### *2.3.1. NcL Implementation on Diverse (Small) Data Sets*

We further demonstrate the versatility of the NcL framework using different experimental memristor chaotic sources to perform classification tasks across 10 diverse small-scale publicly available benchmark datasets, including Iris, Ionosphere, Wine, Banknote authentication, Haberman’s survival, Breast Cancer Wisconsin, Statlog (Heart), Seeds, Sonar, and Penguin. As shown in Figure S11, we find that the test F1 scores obtained from 10 different experimental sources remain comparable to those achieved using the ideal mathematical GLS source, highlighting the robustness and generalizability of memristor chaotic dynamics (Supplementary Table S2). We further validate this capability directly in hardware (discussed earlier, Figure 3a, b) using the IRIS dataset, where both training and testing feature transformations are performed on board. Using 192 input features across 48 training samples and 12 testing samples, we achieve a macro test F1 score of 0.88 at the optimal $\epsilon$ identified from the stochastic resonance response (Figure 4b).

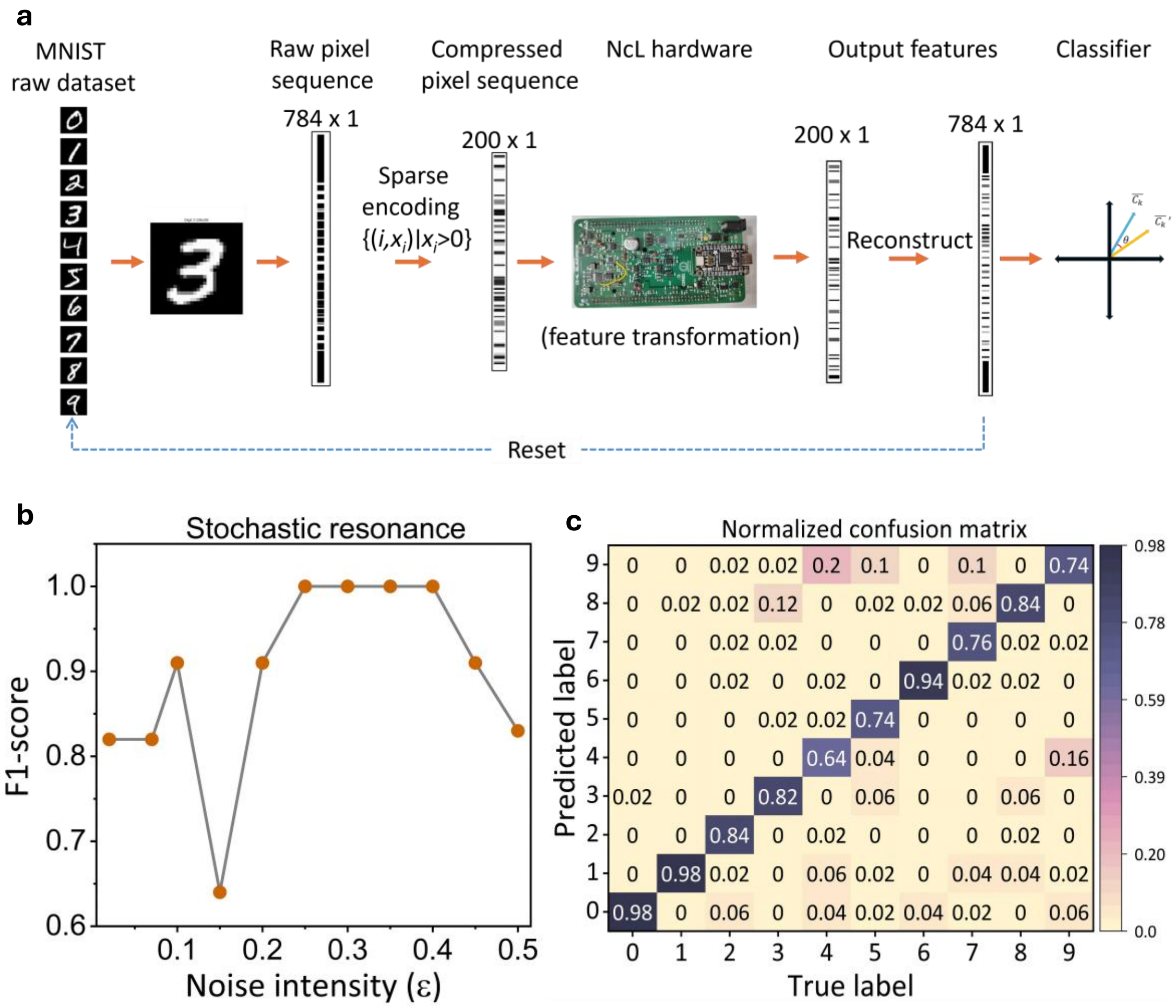

**Figure 4.** Hardware implementation of Neurochaos Learning. a) Schematic of the Neurochaos Learning hardware framework for feature extraction and classification using a chaotic memristive source. b) Stochastic resonance behavior obtained during hardware training on the Iris dataset. c) Normalized confusion matrix for MNIST handwritten dataset classification using (14x14) input images and 50 test samples/class (total 500 test samples).

## 2.4. Performance Metrics

Next, we evaluate NcL in low-data and noisy conditions using a representative experimental memristor trajectory (Ag-YSZ) and benchmark it against the idealized GLS neurochaotic source and conventional deep learning baselines (DL1: ReLU; DL2: sigmoid). In the low-sample regime (1–10 samples per class), and under additive Gaussian noise to the input (Figure 5a, b), NcL implemented with our memristor (Ag-YSZ) chaos consistently outperforms GLS based NcL and DL1, while remaining competitive with DL2, a very mature deep learning algorithm, despite its substantially simpler architecture (Figure S10).

A major limitation of conventional deep learning systems is catastrophic forgetting, where sequential learning of new tasks leads to rapid loss of previously acquired knowledge. This is because the same network weights are repeatedly updated to learn new information, overwriting earlier representations. On the other hand, continual learning enables a system to learn new tasks while retaining previously learned knowledge, similar to how biological systems learn. From an evolutionary point of view, such incremental adaptation is likely to be energetically favourable, as modifying existing internal representations requires substantially less metabolic cost than repeatedly relearning entire representations from scratch. To examine whether experimentally derived physical chaotic trajectories can support this learning paradigm, we implement a continual learning framework in which compact class wise mean representation vectors are stored and incrementally updated as new tasks arrive, enabling sequential adaptation without revisiting prior training data.[34]

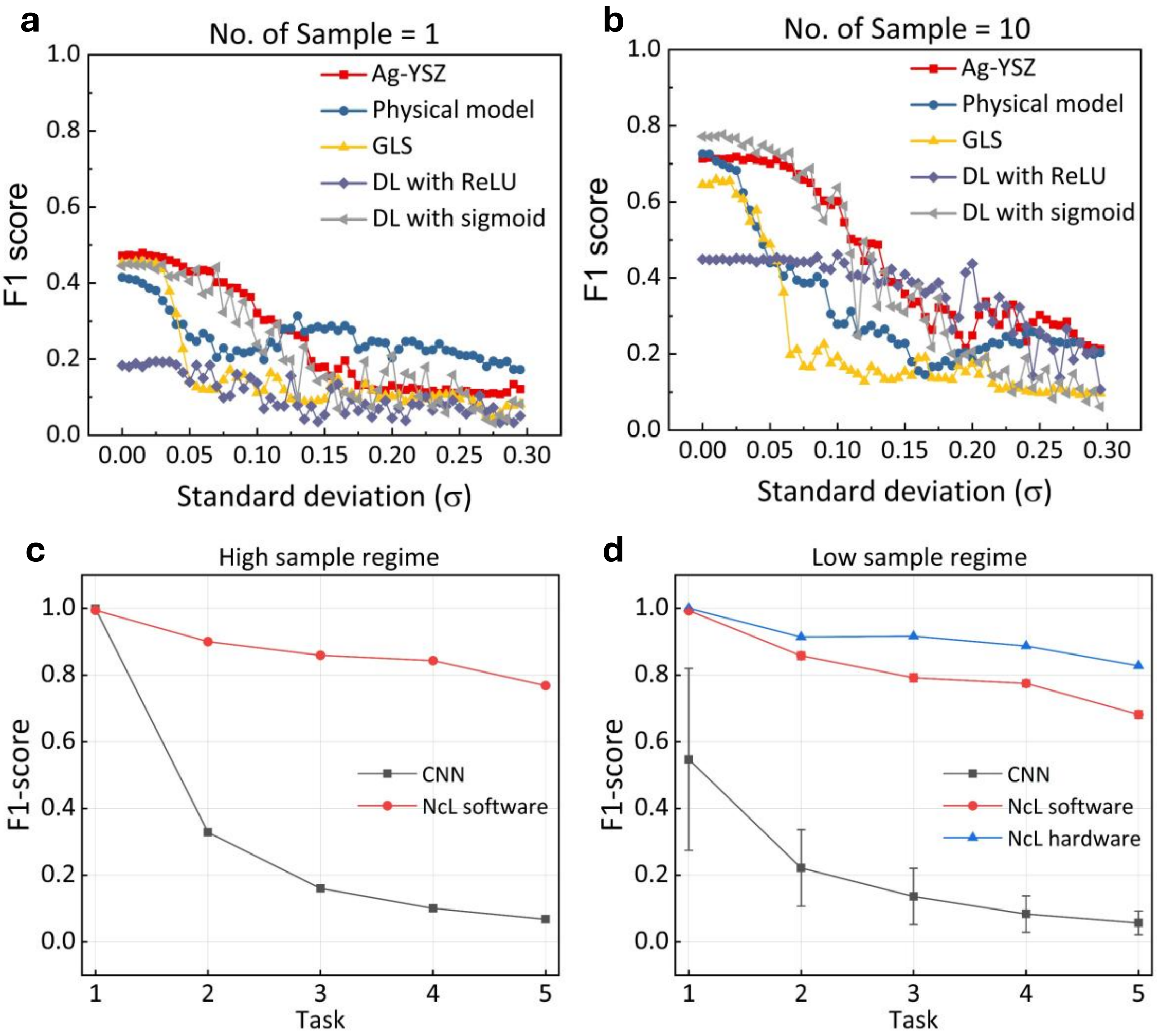

**Figure 5.** Comparison of Neurochaos Learning and deep learning. a,b) Classification performance of NcL using an Ag–YSZ memristor and deep learning models with ReLU and sigmoid activation functions under different noise levels for training sample sizes of 1 and 10 per class, respectively. c,d) Continual learning performance of a CNN, NcL algorithm, and hardware NcL in the high-sample regime (56,000 training and 14,000 test images) and low-sample regime (200 training and 500 test images), respectively.

We assess continual learning performance in an MNIST classification problem, by tracking task-wise F1 score retention across sequential tasks (T1–T5), where each task consists of classifying a distinct pair of digits: T1 (0–1), T2 (2–3), T3 (4–5), T4 (6–7), and T5 (8–9). As expected, a conventional CNN (the architecture details are mentioned in Supplementary Text 5) exhibits severe catastrophic forgetting, with performance rapidly collapsing below 0.1 by T5 in the high-sample regime (Figure 5c). In contrast, NcL with experimental memristor-derived trajectories retains stable task representations, showing only a gradual reduction in macro F1 score from ~1.0 at T1 to ~0.77 at T5. Importantly, we demonstrate this capability directly in our hardware, where the NcL implementation remains consistently robust in the low-sample regime, maintaining F1 scores above ~0.8 across tasks, while the CNN (tested on software) shows substantial degradation and high variability (Figure 5d). This is the first demonstration of a creative, biologically inspired architecture that is immune to the fundamental issue of catastrophic forgetting in deep learning and immense technological advances that are based on DL.

### ***2.4.1. Energy Estimation***

To estimate the energy requirements of the NcL hardware architecture relative to a crossbar-based CNN, we considered the MNIST continual learning configuration used in this work, comprising $14 \times 14$ input images with 67 non-zero pixels per image, five sequential two class tasks, 200 training images in total, and 500 test images. For the experimentally demonstrated NcL implementation, we estimate energy per pixel level nonlinear feature transformation as E = $\int_0^T V(t)I(t)dt$, where $V(t)$ is the applied biasing voltage across the memristor and $I(t)$ is the corresponding current trajectory, and (T) is the duration of one complete feature-extraction event. For a representative memristor trajectory we obtain energy estimate of 1.04 µJ per pixel nonlinear feature transformation and hence for processing 67 active pixels requires ~ 70 µJ per image.

For comparison, we consider LeNet-5, a representative crossbar CNN requiring approximately $3.41 \times 10^5$ multiply and accumulate (MAC) operations per inference. This comprises ~ 283k convolutional and 58k fully connected MACs.[35] Using reasonable estimates of energies per MAC, as 10 and 50 pJ/MAC gives a total consumption of ~ 3.41 and ~ 17.05 µJ per image, respectively. For continual-learning training, we estimate the CNN energy accounting for approximately 3× the forward-pass computation to represent forward and backward propagation and 20 training epochs, whereas NcL requires only a one pass feature transformation. Under these conditions, the total energy for training the 200-image sequence is ~ 14 mJ for NcL hardware, compared with ~ 40.9 mJ and ~ 204.6 mJ for crossbar based LeNet-5 CNNs operating at 10 and 50 pJ/MAC, respectively.

A hardware-oriented modelling of RRAM crossbar based LeNet-5 implementation for MNIST requires an estimated 536.26 µJ per image per training iteration, including the crossbar computation and associated system operations.[36] Using this estimate, the corresponding energy for the 200-image, 20-epoch training schedule considered here is ~ 2.15 J. Overall, the comparison indicates that one-pass, stochastic resonance-based learning strategy of the present electronic NcL implementation can substantially reduce the projected energy required for sequential continual learning by avoiding repeated backpropagation, while being much more efficient by mitigating catastrophic forgetting. The above discussion on energy metrics is summarized in the Table 1.

In a bigger picture perspective, we believe that such a biologically inspired, intrinsic material dynamics-based hardware architecture provides an encouraging direction in search for energy efficient AI hardware.

**Table 1.** Energy comparison of the proposed NcL hardware with crossbar-based implementations

| Architecture/ implementation | Inference energy per image | Continual-learning energy |
| --- | --- | --- |
| NcL hardware (this work) | ~ 69.7 µJ | ~ 14 mJ |
| LeNet-5 CNN, crossbar, 10 pJ/MAC | ~ 3.41 µJ | ~ 40.9 mJ |
| LeNet-5 CNN, crossbar, 50 pJ/MAC | ~ 17.05 µJ | ~204.6 mJ |
| RRAM-crossbar LeNet-5[36] | ~536 µJ | 2.15 J (200×20×536.26 µJ) |

## 3. Conclusion

Inspired by the chaotic dynamics of biological neurons, this work first establishes that a broad class of memristive and ferroelectric systems exhibit deterministic chaos characterized by positive Lyapunov exponents. Building on this discovery, we demonstrate that these material-intrinsic chaotic dynamics can serve as a practical computational resource, transforming a perceived limitation into a functional design principle for intelligent hardware. Using a remarkably simple and physically realizable Neurochaos Learning architecture, we achieve hardware implementation of complex classification tasks spanning small datasets to large benchmarks such as MNIST, while exhibiting robustness against external noise perturbations and catastrophic forgetting, allowing for 1-2 orders of magnitude reduction in energy comparison for continual learning tasks compared to RRAM based cross-bar architechtures. Our results show that mildly chaotic trajectories ($0 < \lambda < 1$) yield superior classification performance, also consistent with the broader observations on biological systems, where weak chaos enables efficient learning.[1,5,33,37] By demonstrating that adaptive learning behavior can emerge directly from the intrinsic dynamics of materials with minimal hardware overhead, this work establishes chaotic in-materio computing as a compelling new paradigm of neuromorphic intelligence and places chaos-based computation firmly on the roadmap of energy efficient next-generation neuromorphic hardware, which can mitigate fundamental problems with deep learning-based AI, i.e. catastrophic forgetting.

## 4. Experimental Section

*Cell Culture and Electrophysiological Recordings*: Primary hippocampal neurons isolated from the brains of postnatal day 2 (P2) Wistar rat pups were seeded onto a custom-fabricated microelectrode array (MEA) chip comprising an $8 \times 8$ electrode layout with an internal reference electrode, following a standard cell culture protocol adapted from Beaudoin *et al.*[22]

All animal experimental procedures were approved by the Institutional Animal Ethics Committee (CAF/ETHICS/981/2023). The neuron-seeded MEA chips were maintained in a $CO_2$ incubator (CellXpert C170, Eppendorf) at 37 °C and 5% $CO_2$. After 13 days *in vitro* (DIV), the MEA chip was mounted on a recording headstage (MEA2100, Multi Channel Systems), and the assembly was transferred back to the incubator. The headstage was connected to a data acquisition interface (IFB-C, Multi Channel Systems), interfaced with a computer running Multi Channel Suite software for signal acquisition. Spontaneous electrical activity was recorded for 20 min at a sampling frequency of 25 kHz. The acquired signals were bandpass filtered between 300 and 3000 Hz using a second-order Butterworth filter for subsequent analysis. The internal reference electrode of the MEA chip served as the ground electrode during recordings.

*Ag-YSZ-TiN MIM Memristor*[14]: A 40 nm thick 7% Y-doped $ZrO_2$ (7YSZ) thin film was deposited by pulsed laser deposition (PLD). The 7YSZ target (1-inch diameter) was synthesized through the conventional solid-state reaction method using $ZrO_2$ (Alfa Aesar, 99.99% purity) and $Y_2O_3$ (Sigma-Aldrich, 99.999% purity) powder precursors. TiN-buffered Si substrates, consisting of a 40 nm TiN layer, were employed for film growth, while the details of TiN deposition are described in ref. [38]. During PLD, the target-to-substrate separation was maintained at 55 mm, and a KrF excimer laser ($\lambda = 248$ nm) was used for target ablation. The laser fluence was set to 0.9 J $cm^{-2}$ with a pulse repetition rate of 2 Hz. The deposition chamber was evacuated to a base pressure of $8 \times 10^{-7}$ mbar, and the 7YSZ films were grown at 800 °C under an oxygen partial pressure of $10^{-2}$ mbar. 80 nm of silver top electrode was deposited using physical vapour deposition system under $10^{-5}$mbar.

*Ag-YSZ-TiN Nanopillar Structured Memristor*: The 40 nm 7YSZ film was grown on a TiN-buffered Si substrate by PLD under the same conditions as for the Ag-YSZ-TiN MIM memristor above.

For nanopillar fabrication, circular patterns with a diameter of 50 μm were defined using a Heidelberg uPG501 direct laser writing system. A positive photoresist (AZ5214E) was spin-coated onto the sample at 4000 rpm, followed by a soft bake at 110 °C for 1 min. The circular features were exposed using the laser writer and developed in AZ726 MIF developer for 35 s to obtain the desired patterns. These patterns were subsequently transferred into the underlying film using reactive ion etching (RIE-X), resulting in well-defined nanopillar structures.

Following nanopillar formation, an overlay alignment step was carried out, and an 80 nm thick Ag top electrode was deposited by physical vapor deposition under a chamber pressure of $10^{-5}$ mbar. Finally, the lift-off process was performed using MLO at 75 °C.

*Ag-hBN-Cu Memristor*[14]: Multilayer hBN was synthesized on Cu substrates using a custom-designed hot-wall chemical vapor deposition (CVD) system, with $BH_3NH_3$ (Sigma Aldrich, 97%, 682098) serving as the precursor. The precursor delivery into the reactor was controlled using a temperature- and pressure-regulated vaporizer unit. Cu foil (Alfa Aesar, 99.8%, 46986) with dimensions of 1 cm × 6 cm and a thickness of 25 μm was employed as the growth substrate.

Before growth, the Cu foil was immersed in dilute hydrochloric acid for 5 min to remove the native oxide layer and subsequently rinsed with deionized (DI) water. The foil was then sequentially cleaned in acetone and isopropyl alcohol for 5 min each to remove residual organic impurities. Immediately after cleaning, the Cu foil was loaded into the reactor chamber and placed at a predetermined position.

The reactor was pumped down to its base pressure and purged with 200 sccm of $H_2$ for 10 min. Thereafter, the temperature was increased to the growth range of 1025–1050 °C for the deposition of multilayer hBN. Following growth, Ag contact pads with a diameter of 50 μm were deposited directly onto the as grown hBN/Cu surface by thermal evaporation through stencil masks to establish electrical contacts.

*Au-Au/AgBr Core–Shell-Au Nanoparticle Network Memristor*[16]: Gold–silver bromide (Au/AgBr) core–shell nanoparticles were synthesized by first preparing Au nanoparticle (NP) scaffolds and subsequently depositing AgBr shells through precipitation. Au seeds (1–2 nm) were obtained by reducing $HAuCl_4$ with $NaBH_4$ in the presence of cetyltrimethylammonium bromide (CTAB). These were grown to 20–30 nm using a CTAB-based growth medium containing ascorbic acid and $HAuCl_4$. The enlarged Au NPs were then treated with $AgNO_3$ under light irradiation and left undisturbed for 24 h, during which bromide ions supplied by CTAB enabled the gradual formation of AgBr shells around the Au cores. The resulting Au/AgBr nanoparticles feature a conductive Au core embedded in an electrochemically active AgBr matrix, forming the functional element of the memristive device.

*Au-$In_2Se_3$-Au 2D Ferroelectric Memristor*[25]: $In_2Se_3$ nanowires in the $\beta''$-phase were synthesized via a catalyst-assisted vapour–liquid–solid (VLS) growth process. A ~5 nm Au–Pd film was sputtered onto a silicon substrate and, upon heating in the furnace, fragmented into nanoparticles that acted as catalysts for nanowire growth. For the precursor, ~10 mg of $In_2Se_3$ powder (Sigma-Aldrich) was placed at the centre of a 2.54 cm tube furnace (Lindberg/Blue M), while the catalystcoated silicon substrate was positioned approximately 10 cm downstream. Before initiating growth, the system was purged repeatedly with argon to remove residual oxygen, reaching a base pressure of ~30 mtorr. The argon flow was then set to 120 s.c.c.m., and the tube pressure was stabilized at ~50 torr. Growth was carried out at 700°C for 5 h, after which the furnace was gradually cooled to room temperature. One nanowire is mounted on TEM insitu biasing chip and connected to the Au electrode by FIB deposited Pt.

*Electrical Characterizations*: We performed all electrical measurements using a Keysight B1500A semiconductor parameter analyzer coupled to a probe station in a dark environment.

## Supporting Information

Supporting Information (Supplementary Text 1 to 5, Figures S1 to S12 and Tables S1 to S2) is appended at the end of this preprint. Video S1 is available from the authors.

## Acknowledgements

P.N. acknowledges funding support from the Wadhwani Innovation Network – Centre of Excellence (WIN-CoE). The authors acknowledge the facilities and technical support provided by the National Nanofabrication Centre (NNFC), the Micro and Nano Characterization Facility (MNCF), and the Advanced Facility for Microscopy and Microanalysis (AFMM) at the Indian Institute of Science (IISc), Bengaluru, for device fabrication and characterization. The authors also acknowledge the Packaging and Systems Facility (PASF), CeNSE, IISc, for support in circuit development and testing. We thank Mr. Ebinesh Abraham and Mr. Anurag T from the Packaging and Systems Facility for their assistance in circuit design, hardware development, and system integration. We also thank Prof. Saurabh Chandorkar for valuable discussions on the averaging logic employed in the hardware implementation. N.N. acknowledges partial financial support from the National Board for Higher Mathematics (NBHM), Department of Atomic Energy, Government of India, under Grant No. 02011/8/2025/NBHM(R.P)/R&D-II/1259.

Generative AI tools were used solely for language editing and sentence restructuring. The authors reviewed the manuscript and take full responsibility for the final text.

## Conflict of Interest

The authors declare no conflicts of interest.

## Author Contributions

V.D., N.N. and P.N. conceptualized the project. V.D., N.N. and P.N. designed the experiments. V.D. performed the electrical characterization of five different memristor devices, conducted the chaotic analysis of the measured trajectories, designed the hardware classification platform and performed the hardware classification measurements. V.D. and J.J. developed the software framework for classification. P.Y. deposited the YSZ thin film used in the Ag–YSZ–TiN memristor. G.S. and V.G. designed the MEA experiments and G.S. performed MEA experiments and data collection. U.G. fabricated the Au–Au/AgBr–Au granular memristor. A.C. assisted with the hardware classification measurements. S.K.P. and U.K. deposited the two-dimensional $In_2Se_3$ thin films and fabricated the corresponding devices. A.R. fabricated and characterized the Ag–hBN–Cu memristors. A.P., R.A., N.N. and P.N. contributed to the interpretation of the data. V.D. and P.N. prepared the original manuscript draft. All authors discussed the results, reviewed and edited the manuscript, and approved the final version. N.N. and P.N. supervised the project. Correspondence should be addressed to P.N. (pnukala@iisc.ac.in) and N.N. (nithin@nias.res.in).

## Ethics Statement

All animal experimental procedures were approved by the Institutional Animal Ethics Committee (CAF/ETHICS/981/2023).

## Data Availability Statement

The data that supports the findings of this study are available within the article and its Supplementary Information. Source data are available in figshare repository.

## Table of Contents

((ToC text of 50–60 words in the third person and a ToC image of 55 mm × 50 mm or 110 mm × 20 mm are requested by Small at submission; please add them here.))

**Supporting Information**

# Neuron-like Material Chaos Enables Energy-Efficient Machine Learning

## Contents

Supplementary Text 1 to 5

Figures S1 to S12

Tables S1 to S2

**Other Supplementary Materials for this manuscript include the following:**

Video S1

## Supplementary Text 1. GLS based Neurochaos Learning algorithm

The conventional NcL architecture has three hyperparameters: the skew parameter $b$ of the one-dimensional chaotic neuron, implemented using the Generalized Lüroth Series (GLS) map (Figure S1), which controls the underlying chaotic dynamics; the noise threshold $\epsilon$, which determines the amount of uncertainty introduced into the input stimulus; and the initial condition $x_0$ of the chaotic trajectory. The GLS neuron evolves according to

$$x_{n+1} = \begin{cases} \frac{x_n}{b}, & 0 \leq x_n < b, \\ \frac{1-x_n}{1-b}, & b \leq x_n \leq 1, \end{cases} \tag{S1}$$

where $0 < b < 1$ defines the partition point of the map. For this range of $b$, the GLS neuron exhibits chaotic dynamics characterized by a positive Lyapunov exponent.[39] The hyperparameters of the NcL architecture are optimized using cross-validation, in which the training dataset is randomly divided into 80% training and 20% validation subsets. NcL demonstrates effective learning through hyperparameter tuning alone and achieves strong classification performance even with limited training data.

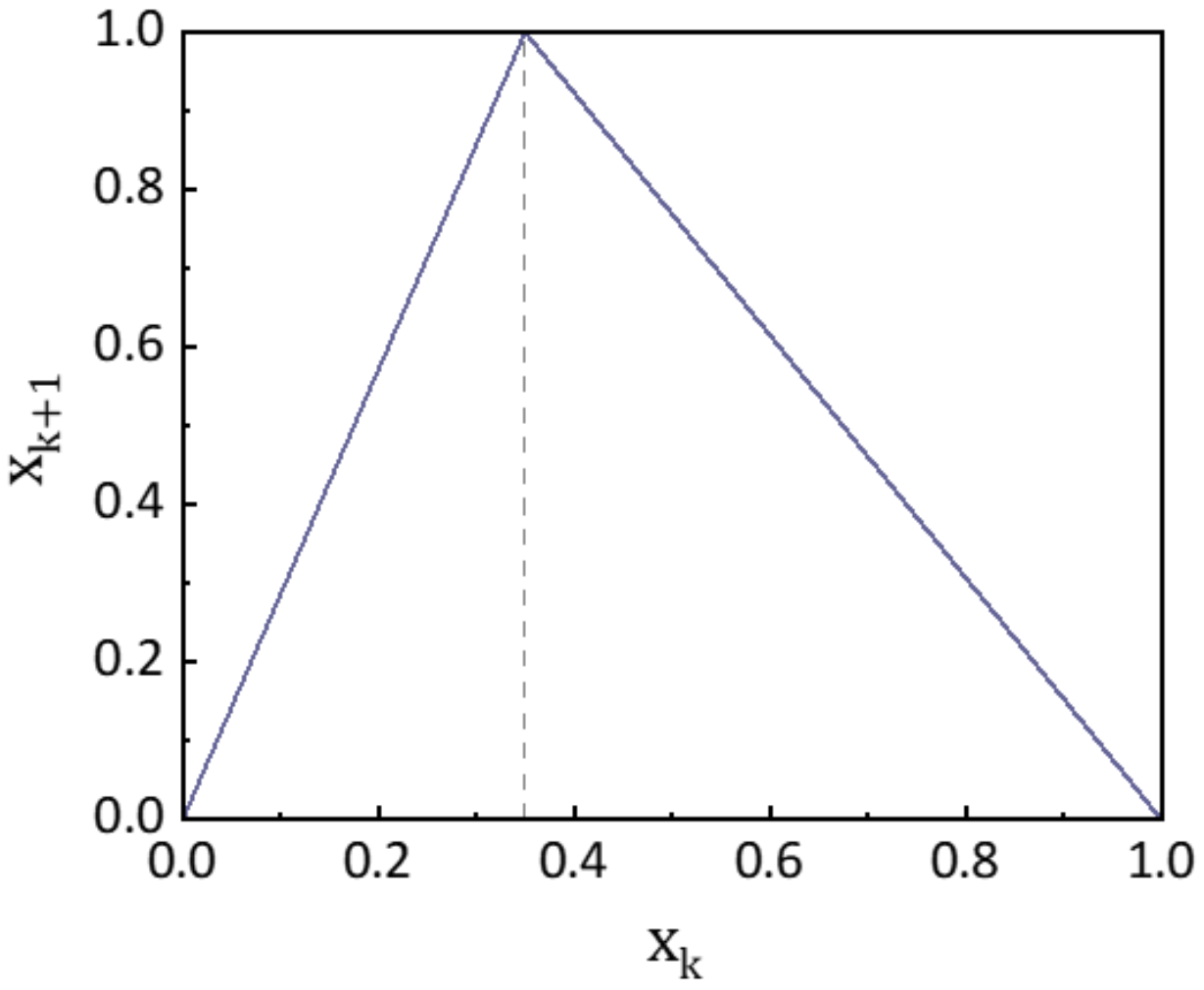

**Figure S1.** Generalized Lüroth Series (GLS) map. The skew parameter $b$ determines the partition point separating the two linear branches and controls the chaotic dynamics of the map. For $0 < b < 1$, the map exhibits a positive Lyapunov exponent and generates chaotic trajectories.

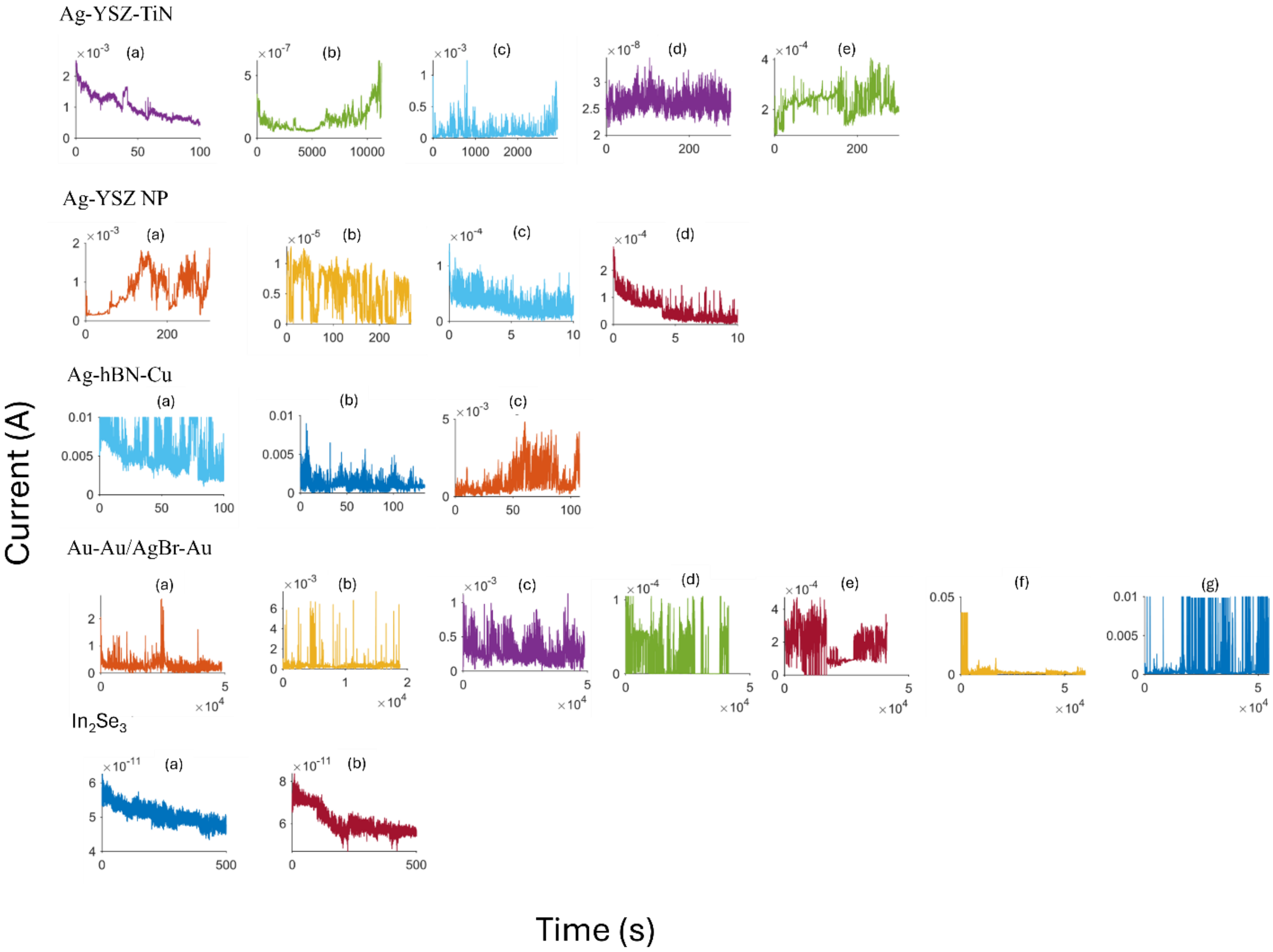

**Figure S2.** Experimental current trajectories recorded from 21 different memristive devices listed in Table S1. Each panel corresponds to a distinct device and measurement condition, illustrating the diversity of temporal dynamics observed across different memristor material systems and architectures. These trajectories constitute the experimental dataset used for the analysis of nonlinear dynamics, chaos, and learning performance presented in this work.

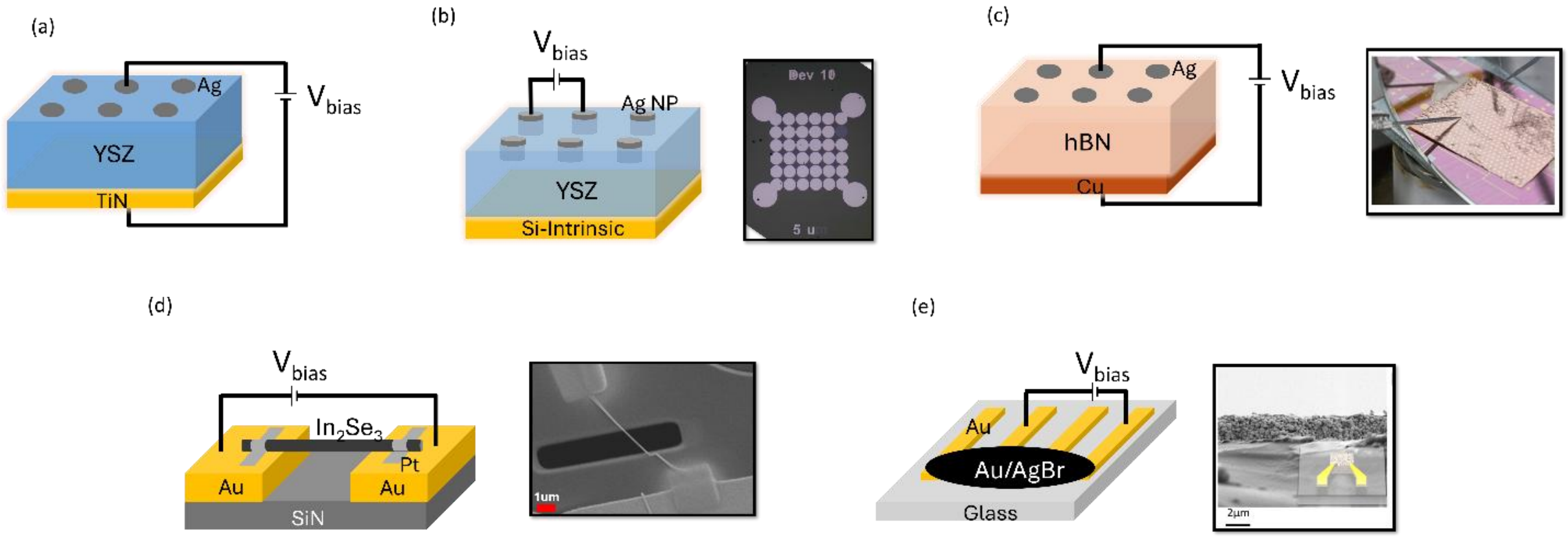

**Figure S3.** Schematic illustrations of the memristive device architectures investigated in this work. a) Vertically stacked Ag–YSZ–TiN electrochemical metallization (ECM) device. b) Lateral Ag nanopillar–YSZ–Ag nanopillar device fabricated on an intrinsic Si substrate. c)

Vertically stacked Ag–hBN–Cu memristor based on a two-dimensional insulating hBN vdW layers. Adapted from Ref. [14], with permission from the Royal Society of Chemistry. d) Lateral Au-$In_2Se_3$–Au memristor with planar electrodes. e) Lateral Au–Au/AgBr nanoparticle–Au memristor fabricated by dropcasting nanoparticles (black region) on a glass substrate. Adapted from Ref. [16] with permission from the Royal Society of Chemistry.

# Supplementary Text 2. Critical-like avalanche dynamics in biological neuronal activity

To examine signatures of self-organized criticality (SOC) in biological neuronal activity, we analyzed spontaneous extracellular electrical signals recorded from cultured hippocampal neurons using a microelectrode array (MEA). The neuronal recordings exhibited irregular fluctuations interspersed with bursts of activity spanning a broad range of amplitudes and timescales (Fig. S4a). Events were identified using an amplitude threshold, and their temporal and statistical properties were examined to characterize scale-free behavior.

The temporal autocorrelation decayed slowly over an intermediate range of timescales and was approximately described by a power law (Fig. S4b):

$$A(t) \propto t^{-0.18}.$$

The event-amplitude distribution was also approximately scale-free over the fitted range, with an exponent of 2.68 (Fig. S4c). Likewise, the inter-event interval distribution exhibited a broad, power-law tail with an exponent of 2.44 (Fig. S4d):

$$P(|\Delta G|) \propto |\Delta G|^{-2.68}, \qquad P(t_{\mathrm{IEI}}) \propto t_{\mathrm{IEI}}^{-2.44}.$$

These distributions are consistent with intermittent activity characterized by events of widely varying amplitudes and waiting times.

To investigate neuronal avalanche statistics, we characterized each avalanche by its size $S$ (number of events within an avalanche) and duration $T$ (number of temporal bins). Both distributions were approximately described by power laws over the fitted ranges (Fig. S4e and f):

$$P(S) \propto S^{-\alpha}, \qquad P(T) \propto T^{-\tau},$$

with maximum-likelihood exponent estimates of $\alpha = 1.697 \pm 0.019$ and $\tau = 1.894 \pm 0.024$. In addition, the mean avalanche size increased with avalanche duration according to (Fig. S4g)

$$\langle S \rangle (T) \propto T^{\frac{1}{\sigma\vartheta z}}, \qquad \frac{1}{\sigma\vartheta z} = 1.260 \pm 0.008.$$

This independently fitted value is close to the exponent predicted by the avalanche scaling relation:

$$\frac{1}{\sigma\vartheta z}_{\mathrm{scaling}} = \frac{\tau - 1}{\alpha - 1} \approx 1.28.$$

Furthermore, the temporal avalanche profiles, shown against normalized time $t/T$ and rescaled using a profile parameter ($\gamma = 0.30, \frac{1}{\sigma\vartheta z} = 1.30$), displayed an approximate collapse toward a common mean profile (Fig. S4h). The profiles retain visible variation, so the collapse is regarded as approximate rather than exact.

Taken together, the slowly decaying temporal correlations, broad event statistics, power-law avalanche distributions, and approximate agreement among scaling exponents provide evidence consistent with critical-like neuronal avalanche dynamics. Although these observations are suggestive of SOC, power-law behavior alone does not establish that the network self-organizes to a critical state. The neuronal recordings therefore serve as a biological reference for comparing intermittent and avalanche-like dynamics with those observed in the nonlinear material systems investigated as sources of chaos for Neurochaos Learning (NcL).

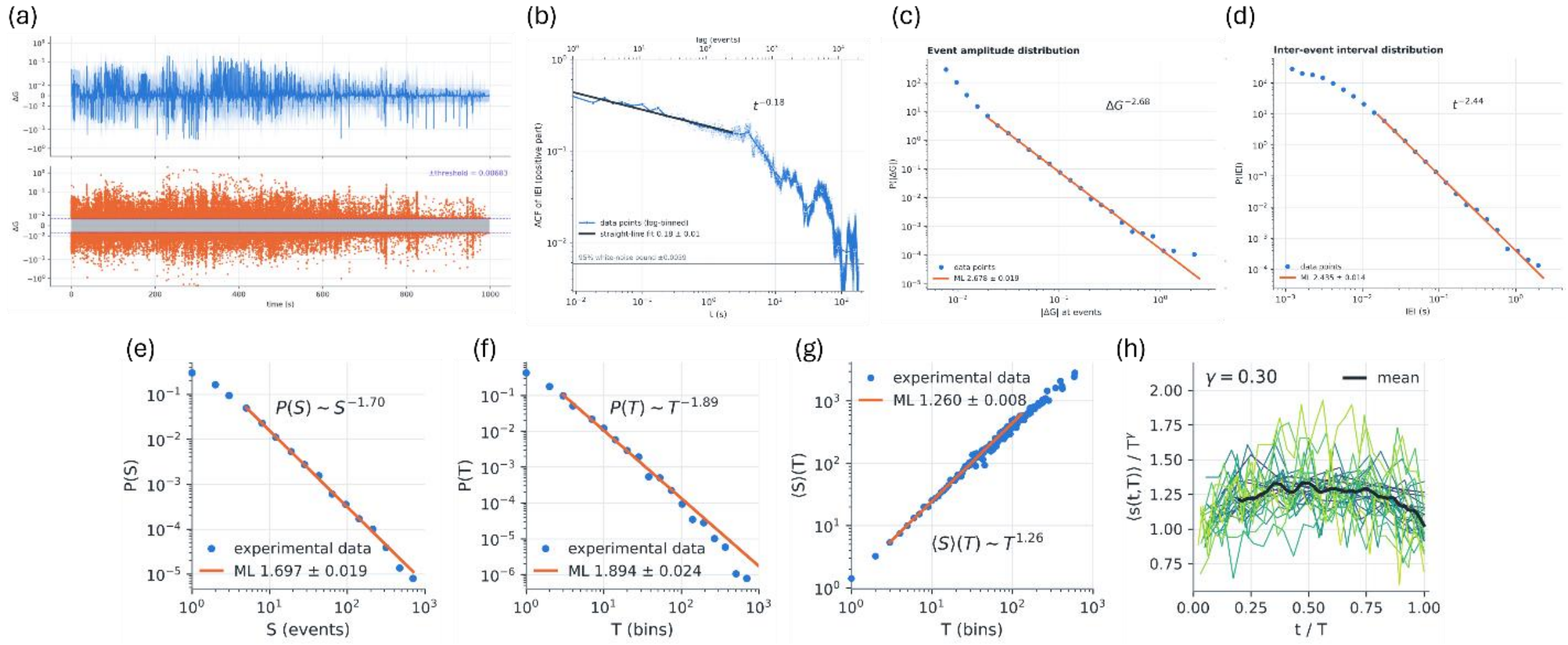

**Figure S4.** Scale-free fluctuations and neuronal avalanche dynamics in cultured hippocampal neurons. a) Representative spontaneous extracellular electrical activity recorded with the MEA and corresponding threshold-based event detection. b) Temporal autocorrelation exhibiting an approximate power-law decay with exponent 0.18. c,d) Event-amplitude and inter-event interval distributions, with fitted power-law exponents of approximately 2.68 and 2.44, respectively. e,f) Avalanche size and duration distributions, with maximum-likelihood exponent estimates $\alpha = 1.697 \pm 0.019$ and $\tau = 1.894 \pm 0.024$. g) Mean avalanche size as a function of duration, exhibiting $\langle S \rangle(T) \propto T^{1.260 \pm 0.008}$. h) Rescaled temporal avalanche profiles for different avalanche durations ($\gamma = 0.30, \frac{1}{\sigma\vartheta z} = 1.30$); the black curve represents the mean profile. The collective scaling signatures are consistent with critical-like avalanche dynamics.

# Supplementary Text 3. Physical model of Ag-hBN memristor avalanche dynamics

## *Physical Network Construction:*

The Ag-hBN memristive system in the high resistance state (HRS) is modeled as a percolative tunneling network of intercalated Ag clusters.[15] The system is represented as a graph consisting of nodes (Ag clusters) and edges (tunneling junctions), consistent with experimental observations.[14] The network is constructed within a two-dimensional domain of size $L \times L$, divided into multiple layers separated by $d_0$ (interlayer spacing of hBN). Nodes are randomly distributed within each layer. An edge between nodes i and j is defined if their separation $D_{ij}$ satisfies a tunneling condition. The conductance of each edge is given by:

$$G_{ij} = G_0 \exp\left(-\beta D_{ij}\right),$$

where, $G_0$ is the maximum conductance, $\beta$ is the inverse tunneling decay length, $D_{ij}$ is the inter-node separation. When a metallic filament forms ($D_{ij} \rightarrow 0$), the conductance reaches:

$$G_{ij}^{\text{on}} = G_{\text{on}}.$$

The dynamics of each edge are governed by two competing processes:

a. Electromigration-driven filament growth

b. Joule heating-driven filament dissolution

The evolution of filament length $z_{ij}$ is described by:

$$\frac{dz_{ij}}{dt} = \mu \frac{V_{ij}}{D_{ij} - z_{ij}} - k z_{ij}, \tag{S2}$$

Where, $\mu$ is the mobility constant, $V_{ij}$ is the voltage across the edge, k is the decay constant.

In dimensionless form,

$$\frac{dz'_{ij}}{dt'} = \mu' \frac{V_{ij}}{D_{ij} - z'_{ij}} - z'_{ij}.$$

Using Euler discretization,

$$z'_{ij}(t + \Delta t) = z'_{ij}(t) + \Delta t \left[ \mu' \frac{V_{ij}}{D_{ij} - z'_{ij}(t)} - z'_{ij}(t) \right] \tag{S3}$$

To capture thermal effects, two parameters are introduced, $G_{cut}$: conductance threshold for filament instability, and RF: reduction factor controlling dissolution rate.

When $G_{ij} > G_{cut}$, filament dissolution occurs:

$$z'_{ij}(t+1) = \begin{cases} z'_{ij}(t) - \frac{1}{RF}, G_{ij} > G_{cut} \\ z'_{ij}(t), otherwise \end{cases} \tag{S4}$$

This formulation enables gradual or abrupt filament rupture depending on RF. At each timestep:

a. Kirchhoff’s laws are solved using modified nodal analysis (MNA) to compute node voltages.

b. Edge voltages $V_{ij}$ are obtained.

c. Filament lengths $z_{ij}$ are updated.

d. Conductance matrix G is updated.

The total current response is recorded over time, forming a stochastic time series. Switching events are extracted from the conductance time series using thresholding. The following quantities are defined, Avalanche size (S), Avalanche duration (T).

Their probability distributions follow:

$$P(S) \sim S^{-\tau}, \tag{S5}$$

$$P(T) \sim T^{-\alpha}, \tag{S6}$$

and the scaling relation:

$$\langle S(T) \rangle \sim T^{1/\sigma\nu z} \tag{S7}$$

The crackling condition is satisfied when:

$$\frac{1}{\sigma\nu z} = \frac{\alpha-1}{\tau-1} \tag{S8}$$

Temporal correlations are characterized by Inter-event interval (IEI) distribution and Autocorrelation function A(t).

For critical dynamics,

$$A(t) \sim t^{-\gamma}$$

and the power spectrum follows:

$$S(f) \sim \frac{1}{f^{\beta}}$$

Network behavior is governed by two key parameters:

$G_{cut}$: controls balance between formation and dissolution

RF: controls dissolution granularity

A phase diagram in ($G_{cut}$, RF) space reveals:

Non-critical regime: exponential decay, no correlations

Critical regime: power-law avalanches, long-range correlations

Percolative regime: monotonic conductance increase (LRS transition)

Criticality emerges only in a narrow region where filament formation and dissolution dynamically balance as shown in Figure S6a. This stochastic, edge-driven network naturally produces nonlinear transformations, temporal memory, and tunable dynamics via physical parameters.

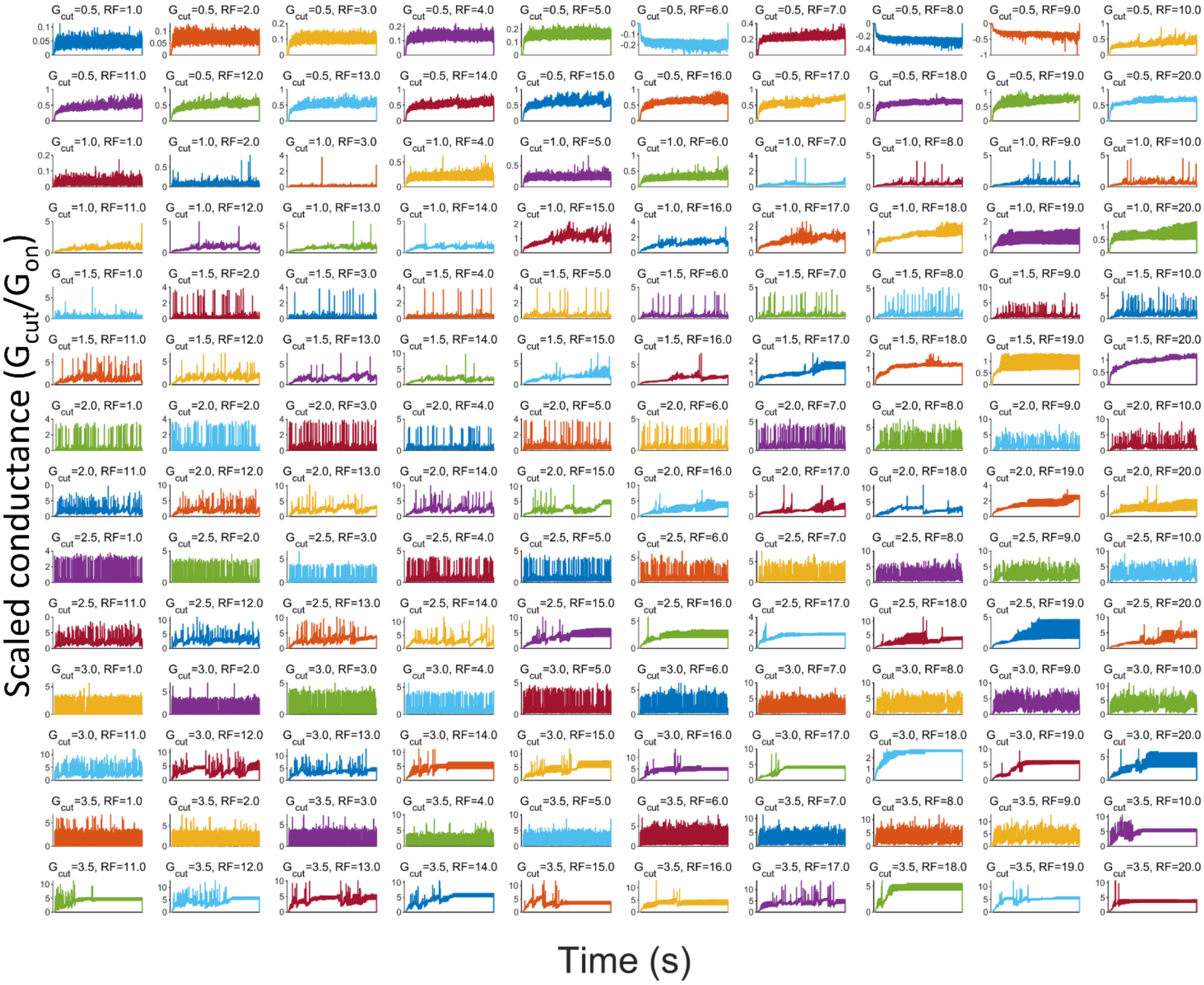

**Figure S5.** Simulated conductance trajectories produced by the physical model across different combinations of conductance cutoff $G_{\text{cut}}$ and reduction factor RF. Each panel represents a distinct parameter combination and illustrates the diversity of temporal dynamics generated by the model.

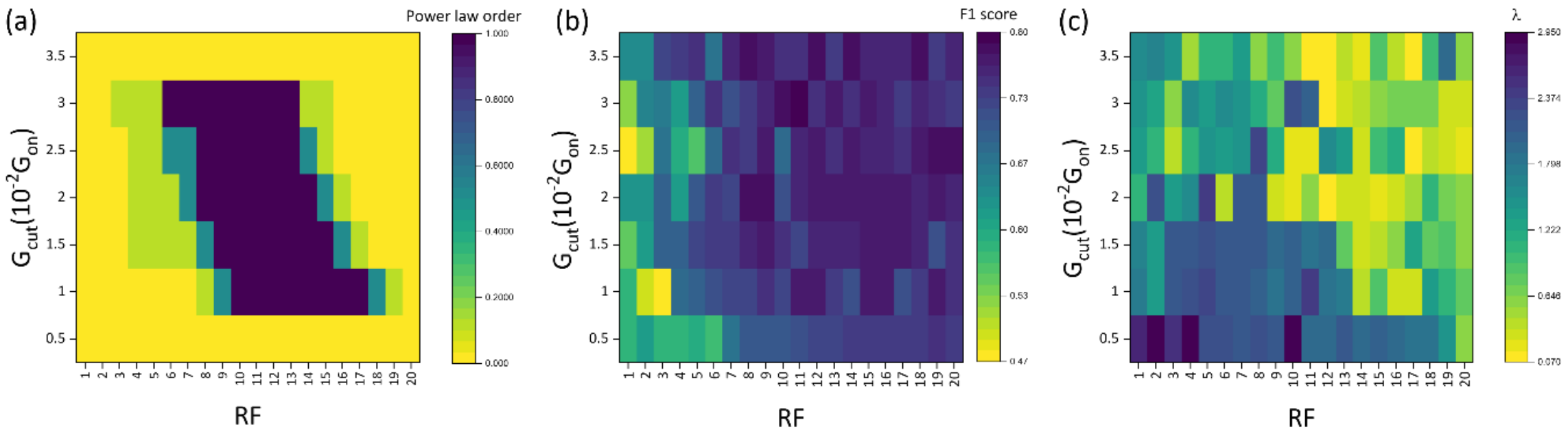

**Figure S6.** a) Phase diagram obtained from network simulations as a function of the conductance cutoff $G_{\text{cut}}$ and reduction factor RF. Regions are classified according to the scaling behavior of the interevent interval distribution. The violet region displays robust power-law scaling spanning two decades and obeys the crackling-noise relation (Equation S8), whereas the dark- and light-green regions exhibit power-law scaling over approximately one decade but do not follow the crackling relation. The yellow region corresponds to non power law dynamics. b) F1-score map for MNIST classification obtained using simulated trajectories at each parameter combination ($G_{\text{cut}}$, RF). Adapted from Ref. [15]. c) Lyapunov exponent map corresponding to all simulated $(G_{\text{cut}}, RF)$ parameter combinations.

## Supplementary Text 4. Characterization of chaotic dynamics

The underlying dynamics involved in the current fluctuations measured from the memristor can be understood through a higher-dimensional phase-space reconstruction. Time-delay embedding supported by Taken’s theorem is one of the well-proven methods of reconstructing a higher-dimensional phase space from a one-dimensional time series and we utilize this technique for our analysis. To perform phase-space reconstruction using the time-delayed embedding technique, we need to estimate two key parameters: the delay parameter ($\tau$), which specifies the time delay to plot the time series against itself, and the embedding dimension parameter (D), where $D - 1$ represents the number of times the time series must be plotted against itself using the delay $\tau$. We estimate these parameters by computing two standard functions: Average Mutual Information (AMI) and False Nearest Neighbor (FNN).

### *a. Average Mutual Information (AMI):*

This method was developed by Fraser and Swinney (1986) to determine the optimal time delay in the embedding of a one-dimensional time series, focusing on finding coordinates that are as independent as possible.[40] The AMI, $MI(I(t), I(t + τ))$ between the original current-time series $I(t)$ and its time-shifted version $I(t + τ)$ is defined as:

$$MI\big(I(t), I(t + τ)\big) = \sum_{i,j} p_{ij}(τ) \log\left(\frac{p_{ij}(τ)}{p_i p_j}\right)$$

where $p_i$ represents the probability that $I(t)$ is in bin i, and $p_{ij}(τ)$ is the joint probability that $I(t)$ is in bin i and $I(t + τ)$ in bin j. Figure S7(b) shows the plot of AMI with different time delays corresponding to the one-dimensional time series shown in Figure S7(a). AMI drops below the value of 1/e at a delay of $τ = 3$, and we consider this to be the time delay.

### ***b. False Nearest Neighbor (FNN):***

In the False Nearest Neighbor (FNN) method, we first construct a D-dimensional time series $I'(t)$ from the original one-dimensional time series $I(t)$ as:

$$I'(t) = \big(I(t), I(t + τ), \ldots, I(t + (D - 1)τ)\big)$$

In this D-dimensional space, we calculate the distance between $I(t)$ and its $r^{th}$ nearest neighbor, determined by the distance criterion $R_{tot}$ (where $R < R_{tot}$, also known as the first distance criterion for separating false neighbors).

This distance is given by,

$$R_D^2(t, r) = \sum_{k=0}^{D-1} \left[I(t + kτ) - I^{(r)}(t + kτ)\right]^2$$

Next, we calculate the distance between $I(t)$ and the same $r^{th}$ nearest neighbor after embedding the time series into $D + 1$ dimensions. The new distance is,

$$R_{(D+1)}^2(t, r) = R_D^2(t, r) + \left[I(t + Dτ) - I^{(r)}(t + Dτ)\right]^2$$

If the distance between $I(t)$ and its $r^{th}$ nearest neighbor in the $D + 1$ dimensional space do not change significantly then the embedding is sufficient. In this case, the embedding dimension D is considered adequate, and the false neighbors are effectively separated. If the distance changes by more than a threshold $A_{tot}$ (known as the second distance criterion for separating false neighbors), further embedding is required. The embedding process continues iteratively, with the time series being embedded with estimated the time delay. After each embedding, we calculate the distances between $I(t)$ and its $r^{th}$ nearest neighbors. If the number of false nearest neighbors decreases to zero, or if further embeddings do not reduce the number of false nearest neighbors, the embedding process stops. However, if the number of false nearest neighbors begins to increase, the embedding continues until an optimal dimension is found. Figure S7 (c) shows the plot of FNN with different number of embeddings. For the time series shown in Figure S7(a), the FNN drops to a minimum value at 3. Hence, we consider $D = 3$ as sufficient embedding for the time series. We finally plot the phase-space reconstructed from the one-dimensional time series (Figure S7(a)) against itself with a time lag of $\tau$ and $2\tau$ ($\tau = 3$) as shown in Figure S7 (d).

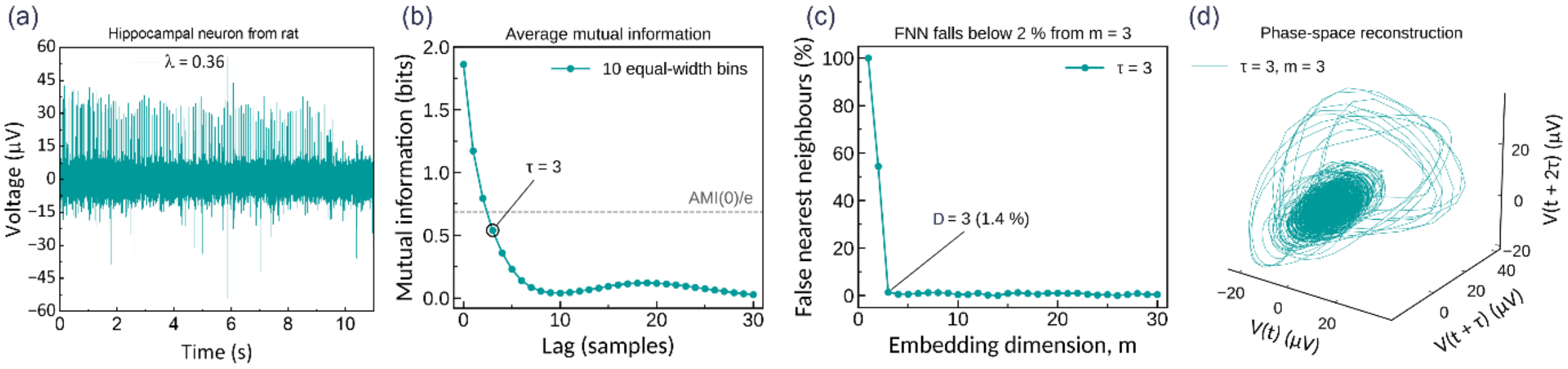

**Figure S7.** Phase-space reconstruction analysis of biological neuron firing. a) Biological neuron trajectory. b) Average mutual information used to estimate the optimal time delay for embedding. c) False nearest neighbor analysis used to determine the embedding dimension. d) Three-dimensional reconstructed phase spaces generated using the embedding parameters obtained from the AMI and FNN analyses. The reconstructed attractor reveals the underlying nonlinear dynamics of the biological neuron.

### *c. Lyapunov Exponent ($\lambda$):*

Next, we calculate the Lyapunov exponent ($\lambda$) that tells whether the underlying dynamical system exhibits chaotic behavior or not depending on the sign of $\lambda$. If $\lambda$ is positive the system exhibits chaos (sensitive dependance on initial condition). For the memristive device, we only have the one-dimensional current time series that are measured at different resistance states of the device. So, we use the TISEAN package that calculates Lyapunov exponent for a non-linear time series data. We use the estimated values of $\tau$ and D from AMI and FNN respectively as described in the AMI and FNN subsections of Supplementary Text 4 for the calculation of $\lambda$. The exponent values for all the memristive device firings are listed in Table S1. The positive values of $\lambda$ for all the firings indicate all trajectories are chaotic, with $0 < \lambda < 1$ being mild, and more being strong.

**Table S1.** Estimated Lyapunov exponent for 21 different memristive device trajectories

| Device architecture | Lyapunov exponent (λ) |
| --- | --- |
| Ag-YSZ-TiN | (a) 0.53 |
| | (b) 1.09 |
| | (c) 0.67 |
| | (d) 0.79 |
| | (e) 0.72 |
| Ag-YSZ-Ag nanopillars | (a) 1.27 |
| | (b) 0.99 |
| | (c) 0.67 |
| | (d) 0.5 |
| Ag-hBN-Cu | (a) 2.21 |
| | (b) 1.99 |
| | (c) 1.33 |
| Au-Au/AgBr nanoparticle-Au | (a) 0.6 |
| | (b) 1.72 |
| | (c) 0.5 |
| | (d) 0.81 |
| | (e) 0.61 |
| | (f) 0.74 |
| | (g) 0.14 |
| Au-$In_2Se_3$-Au | (a) 1.53 |
| | (b) 1.14 |

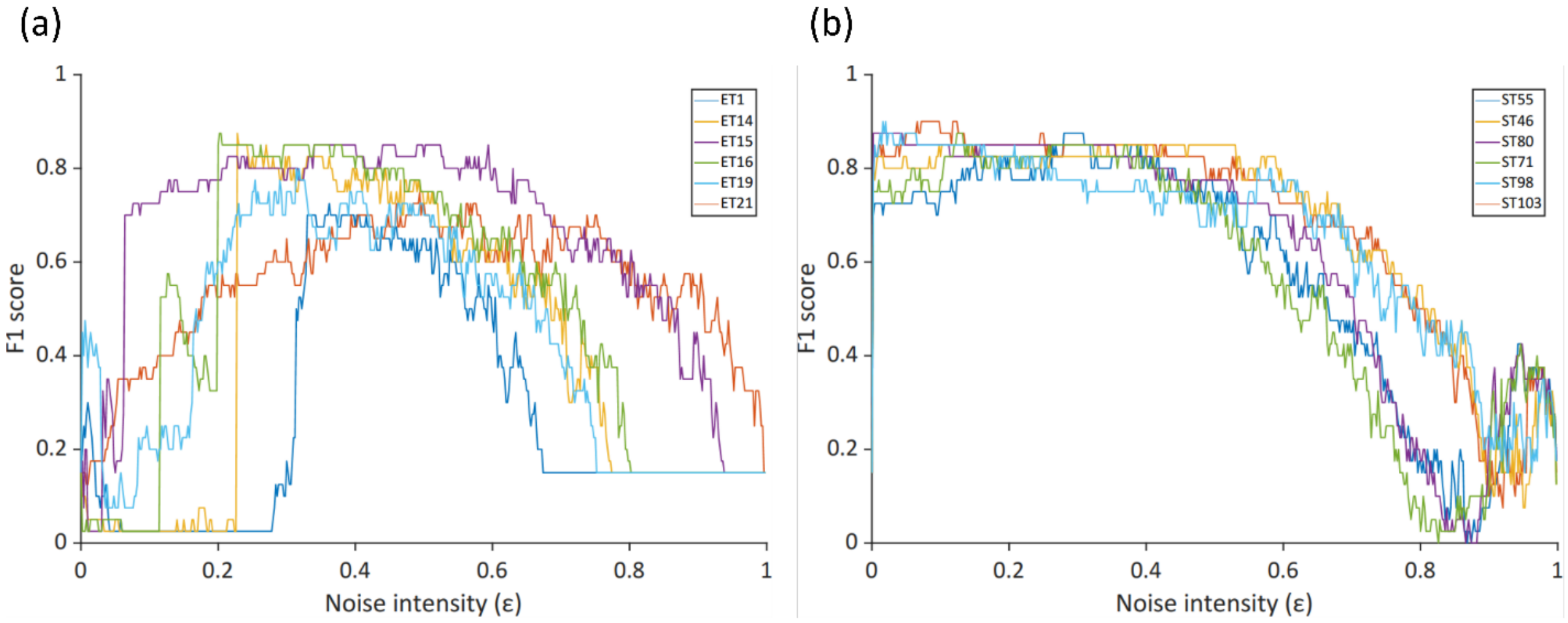

**Figure S8.** F1 score as a function of noise intensity $\epsilon$ for the Neurochaos Learning (NcL) framework using a) experimental trajectories and b) simulated trajectories. Each curve corresponds to a different trajectory. The dependence of classification performance on $\epsilon$ reveals trajectory-dependent stochastic resonance characteristics and identifies the range of noise intensities yielding optimal learning performance.

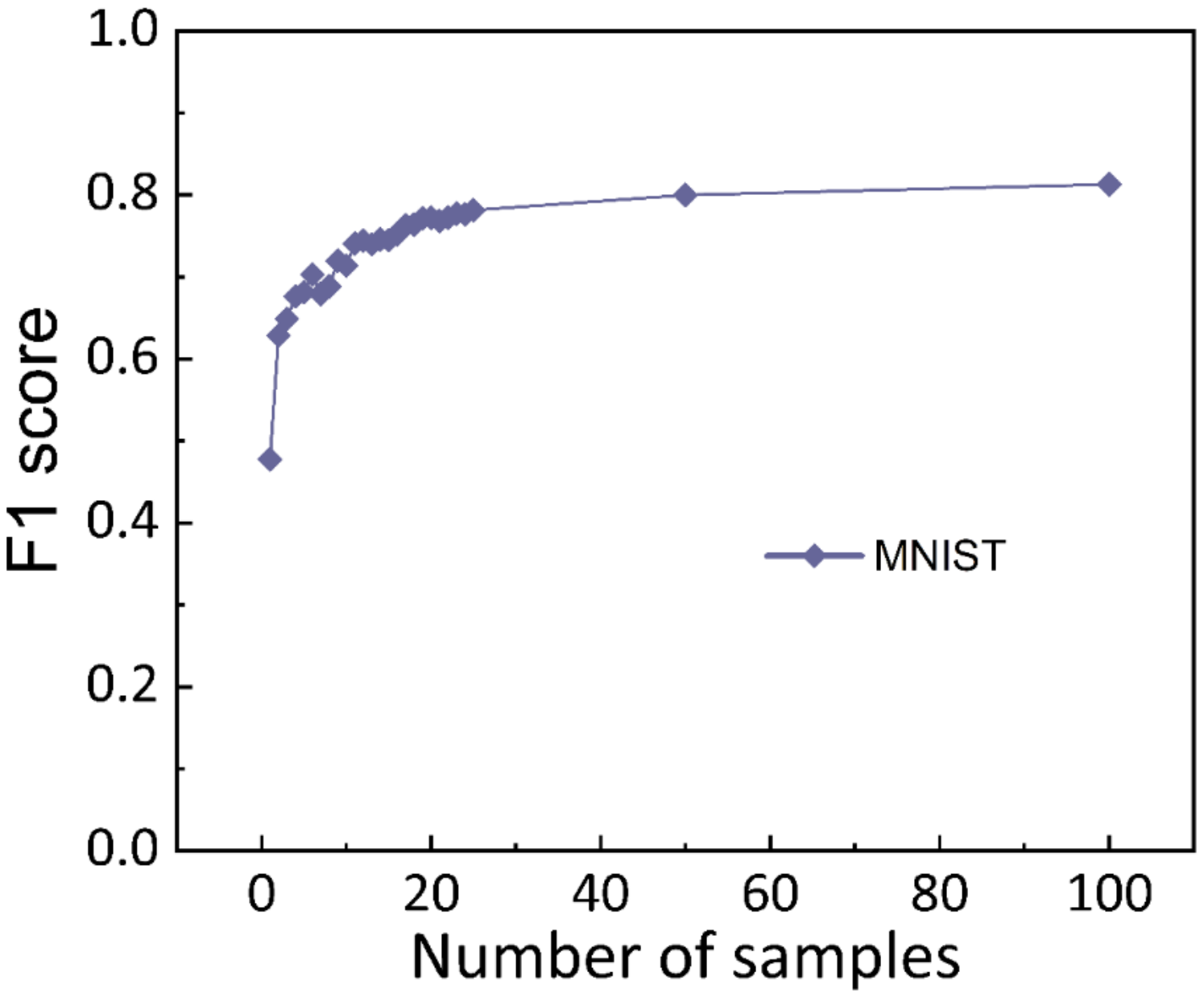

**Figure S9.** F1 score on the MNIST dataset as a function of the number of training samples per class. Performance improves with increasing training data and saturates nearly 21 samples per class, with only marginal gains observed for larger training sets.

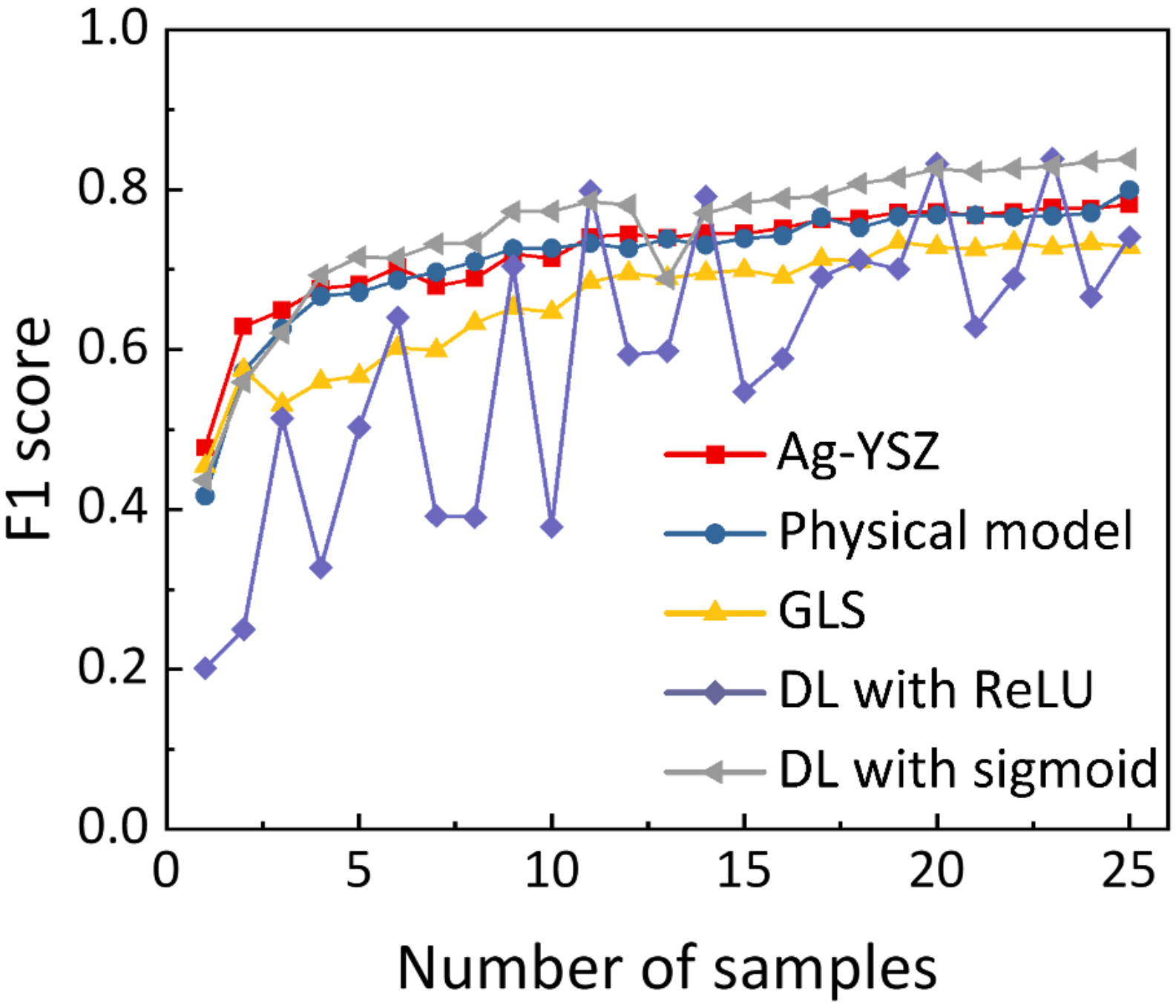

**Figure S10.** Classification performance as a function of the number of training samples per class for different learning substrates on the MNIST dataset. Results are shown for experimental

Ag–YSZ memristor trajectories, trajectories generated by the physical model, the conventional Generalized Lüroth Series (GLS) neuron, and deep learning models with ReLU and sigmoid activation functions. The Ag–YSZ device and its corresponding physical model achieve comparable performance across the entire range of training samples. Both NcL implementations exhibit strong learning performance in the low-data regime, demonstrating the effectiveness of memristor-derived chaotic dynamics for sample-efficient classification.

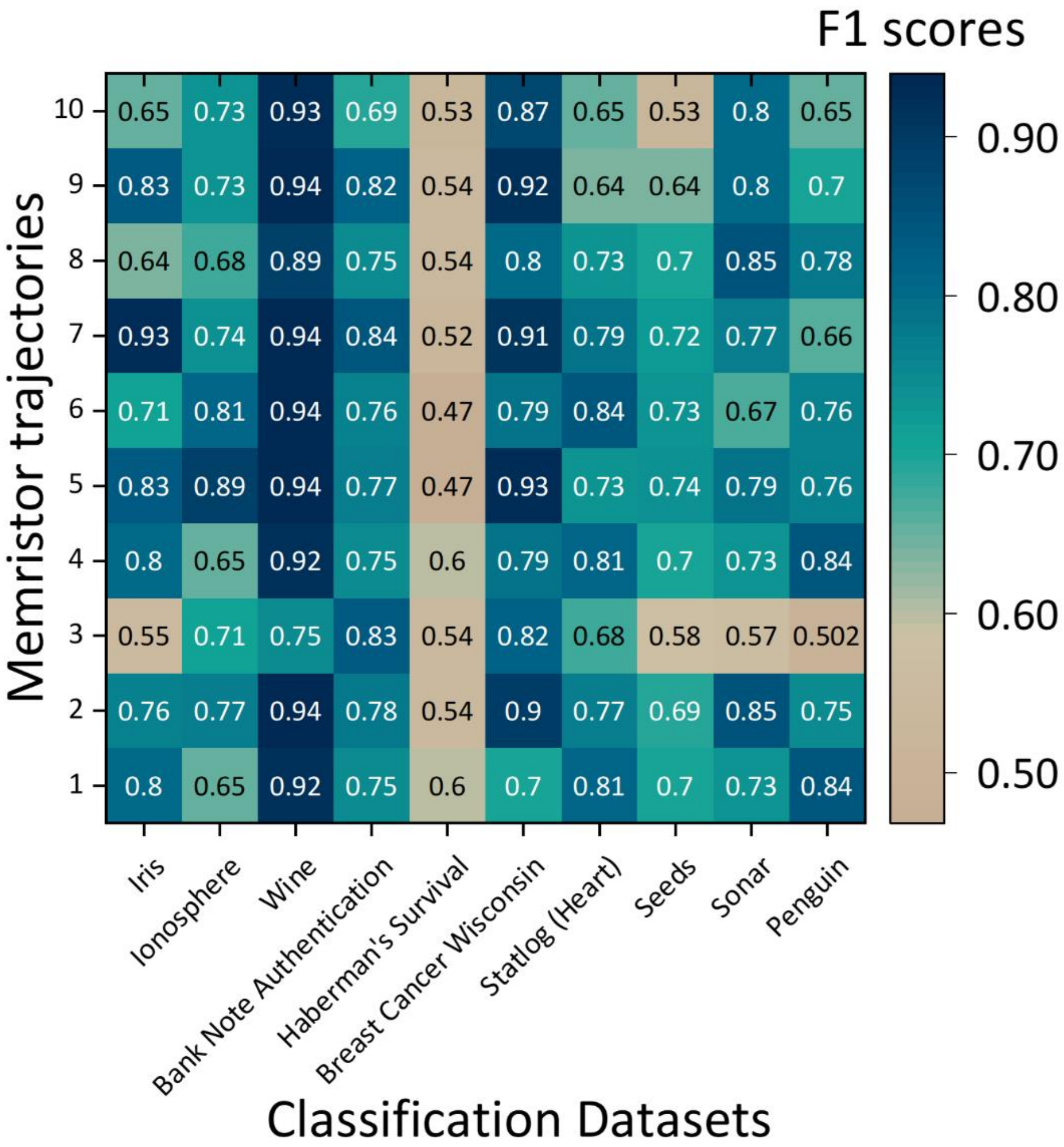

**Figure S11.** Classification performance of the Neurochaos Learning (NcL) framework on ten benchmark datasets spanning diverse application domains: Iris, Ionosphere, Wine, Banknote Authentication, Haberman's Survival, Breast Cancer Wisconsin, Statlog (Heart), Seeds, Sonar, and Penguin. Rows correspond to different memristor firing trajectories used as the dynamical substrate for learning, while columns correspond to the classification datasets. The color scale and overlaid values indicate the achieved F1 scores. The consistently strong performance across multiple trajectories and datasets demonstrates its applicability to diverse classification

problems involving biological, medical, agricultural, financial, geological, and signal-processing data.

**Table S2.** Performance comparison of NcL with Memristor trajectories and 1D GLS piecewise chaotic map for diverse dataset classification tasks.

| Datasets | macro F1 score with Memristor trajectories | macro F1 score with GLS[10] |
| --- | --- | --- |
| Iris | 0.93 | 1.0 |
| Ionosphere | 0.89 | 0.86 |
| Wine | 0.94 | 0.97 |
| Bank Note Authentication | 0.84 | 0.84 |
| Haberman’s survival | 0.6 | 0.56 |
| Breast Cancer Wisconsin | 0.93 | 0.93 |
| Statlog (Heart) | 0.84 | 0.73 |
| Seeds | 0.74 | 0.84 |
| Sonar | 0.85 | - |
| Penguin | 0.84 | - |

## Supplementary Text 5. Convolutional Neural Network Baseline for Continual Learning

As a benchmark for continual learning, we implemented a conventional convolutional neural network (CNN) trained sequentially on the Split-MNIST benchmark. The network consisted of two convolutional blocks followed by two fully connected layers. The first convolutional layer employed 16 filters of size $(3 \times 3)$ with zero padding of one pixel, followed by a rectified linear unit (ReLU) activation and $(2 \times 2)$ max-pooling. The second convolutional layer employed 32 filters of size $(3 \times 3)$ with the same padding, followed by ReLU activation and $(2 \times 2)$ max-pooling. The resulting $(32 \times 7 \times 7)$ feature maps were flattened and passed through a fully connected layer containing 128 hidden units with ReLU activation. A final fully connected layer with 10 output neurons produced class scores for the ten MNIST digits. The CNN was trained using the Adam optimizer with a learning rate of $(10^{-3})$ and a batch size of 128. The cross-entropy loss function was used for optimization. During continual learning experiments, the network was trained sequentially on five Split-MNIST tasks: (T1 = {0,1}), (T2 = {2,3}), (T3 = {4,5}), (T4 = {6,7}), and (T5 = {8,9}). For each task, training was performed for three epochs using only samples belonging to the current task. To establish a naïve continual learning baseline, no replay buffer, rehearsal strategy, parameter regularization, or memory-consolidation mechanism was employed. Consequently, network parameters were updated exclusively using data from the current task, allowing catastrophic forgetting to emerge naturally. After completion of each task, performance was evaluated on the cumulative set of test classes encountered up to that stage. Predictions corresponding to classes not yet observed during training were masked during inference to ensure a fair comparison with the Neurochaos Learning framework. Performance was quantified using the macro-averaged F1 score.

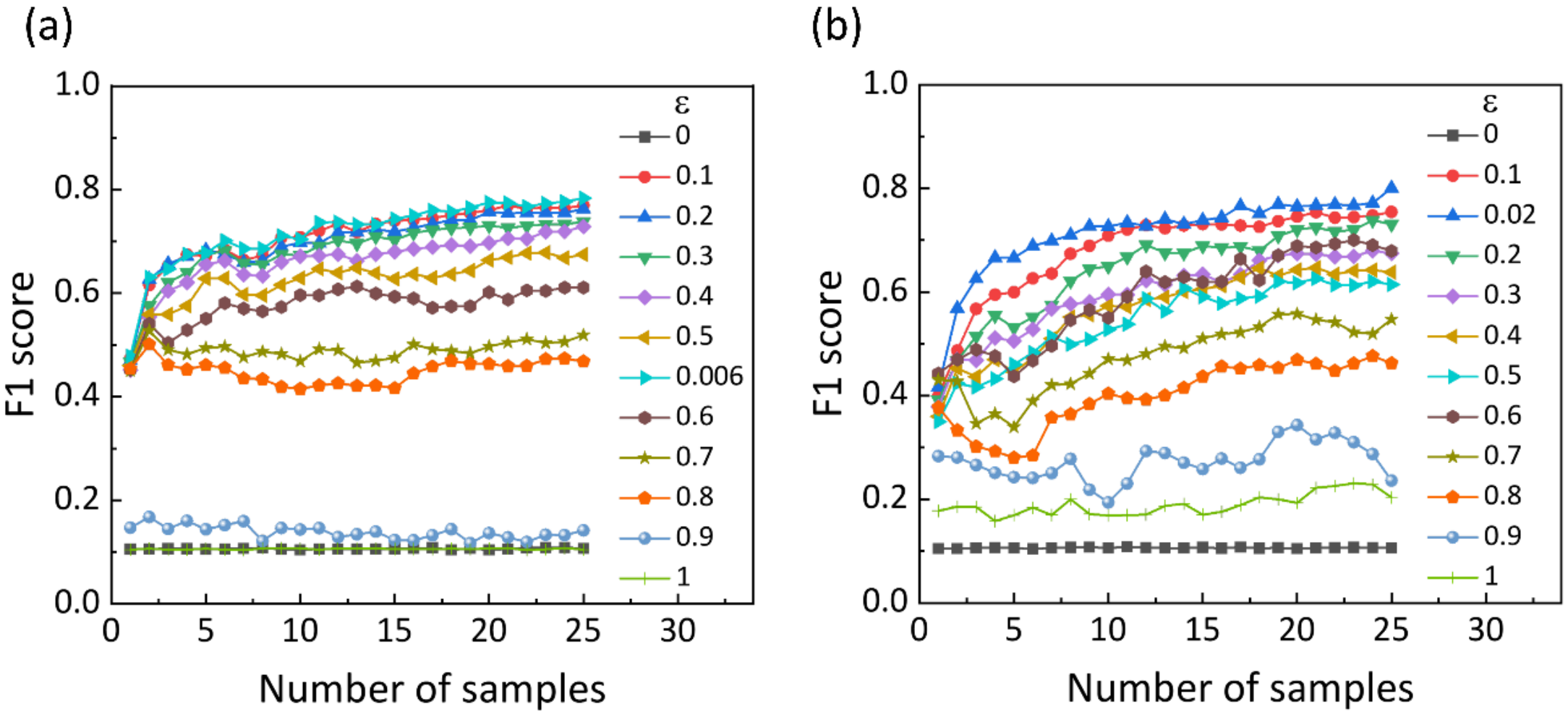

**Figure S12.** Dependence of classification performance on the number of training samples and noise intensity $\epsilon$ in the Neurochaos Learning (NcL) framework. F1 score is plotted as a function of the number of training samples per class for a) Ag-YSZ-TiN and b) simulated trajectory from physical model at $G_{cut} = 0.01\ G_{on}$ and RF = 10. Each curve corresponds to a different noise intensity. For both trajectories, classification performance is maximized within an intermediate range of noise intensities, whereas excessively low or high noise levels result in degraded performance. These results demonstrate the existence of an optimal noise intensity characteristic of stochastic resonance in NcL

**Video S1.** Correlated current fluctuations arising due to percolated intercluster dynamics at a constant voltage bias of 1V and parameter combination of $G_{cut} = 0.01G_{on}$, RF=10 in HRS of Ag-hBN-Cu memristor model. Adapted from Ref. [15] with permission.